\documentclass[journal]{IEEEtran}

\ifCLASSINFOpdf
\usepackage{latexsym}
\usepackage[dvipsnames]{xcolor}
\usepackage{cite}
\usepackage{tabto}
\usepackage{amsmath,amssymb,amsfonts}
\usepackage{algorithmic}
\usepackage{graphicx}
\usepackage{textcomp}
\usepackage{blindtext}
\usepackage{rotating}
\usepackage{multirow}
\usepackage{pifont}
\usepackage{placeins}
\usepackage{float}
\usepackage{dblfloatfix}
\usepackage[hidelinks]{hyperref}
\usepackage{marvosym}
\usepackage{gensymb}
\usepackage{textcomp}
\usepackage{tikz,stackengine}
\usepackage{array}
\usepackage[T1]{fontenc}
\usepackage{colortbl}
\usepackage{algorithm2e}
\usepackage{ragged2e}
\usepackage{xpatch}
\usepackage{float}

\newcommand{\cmark}{\ding{51}}%
\newcommand{\xmark}{\ding{55}}%

\usepackage{pgfplots}
\pgfplotsset{width=7cm,compat=1.8}

\hypersetup{
    colorlinks,
    linkcolor={red!50!black},
    citecolor={blue!50!black},
    urlcolor={blue!80!black}
}

\graphicspath{{./images/}}
\else
\fi

\begin{document}
%
\title{Lane Detection and Tracking Datasets:\\Efficient Investigation and New Measurement by a Novel \textquotedbl Dataset Scenario Detector\textquotedbl \hspace{0.001cm} Application}
%
\author{Hossein~Maghsoumi,~\IEEEmembership{Member,~IEEE}, Nasser~Masoumi,~\IEEEmembership{Member,~IEEE},~and~Babak~Nadjar~Araabi,~\IEEEmembership{Member,~IEEE}

\thanks{Hossein Maghsoumi is with the Circuits and Systems and Test Laboratory (CST-Lab), School of Electrical and Computer Engineering, College of Engineering, University of Tehran, Tehran 1439957131, Iran (E-mail: h.maghsoumi@ut.ac.ir).}
\thanks{Nasser Masoumi, Professor, the Director of Circuits and Systems and Test Laboratory (CST-Lab), is with the School of Electrical and Computer Engineering, College of Engineering, University of Tehran, Tehran 1439957131, Iran (E-mail: nmasoumi@ut.ac.ir).}
\thanks{Babak Nadjar Araabi, Professor, the Director of Machine Learning and Computational Modeling Laboratory (MLCM-LAB), is with the School of Electrical and Computer Engineering, College of Engineering, University of Tehran, Tehran 1417466191, Iran (E-mail: araabi@ut.ac.ir).}
\thanks{This is the author accepted manuscript of an article
published in IEEE Transactions on Instrumentation and
Measurement, vol. 73, pp. 1--16, 2024, Art. no. 5007716.
The final published version is available at:
\url{https://doi.org/10.1109/TIM.2024.3351240}.}
\thanks{\copyright~2024 IEEE. Personal use of this material
is permitted. Permission from IEEE must be obtained for
all other uses, in any current or future media, including
reprinting/republishing this material for advertising or
promotional purposes, creating new collective works, for
resale or redistribution to servers or lists, or reuse of
any copyrighted component of this work in other works.}
}

\markboth{}%
{}
%


\maketitle
\begin{abstract}
Autonomous driving research is critically dependent on extensive amounts of real-world data to develop, test, and evaluate systems before deployment in public roadways. 
At different levels of autonomous driving, one of the most significant and fundamental parts for understanding the environment is the lane detection and tracking system.
However, there is no fair comparison between algorithms because of the lack of publicly available datasets, standard evaluation procedures, and uniform metrics in past studies.
This paper presents a comprehensive study of publicly available datasets to support the research and development of algorithms in lane detection and tracking systems.
Depending on the scenes involved, each lane dataset challenges the accuracy and robustness KPIs of the lane detection algorithms to varying degrees. 
For the first time, we present a new measurement on the lane datasets that displays the number of challenging scenarios in the KPIs parameters.
For this purpose, we designed and implemented the effective \textquotedbl Dataset Scenario Detector\textquotedbl \hspace{0.001cm} application, which allows the analysis of large datasets and has Excel outputs.
\end{abstract}

\begin{IEEEkeywords}
Autonomous Driving, Dataset Scenario Detector, Lane Datasets, Lane Detection and Tracking Systems, Lane KPIs Measurement.
\end{IEEEkeywords}

\IEEEpeerreviewmaketitle

\section{Introduction}

\IEEEPARstart{T}{he} world of autonomous driving consists of several dimensions. 
It is possible to enhance autonomous driving by using technology at several levels, from no automation to complete autonomy.
Advanced driver assistance systems (ADAS) and autonomous vehicles (AV) are intended to help save millions of lives worldwide, eliminate traffic, and reduce emissions \cite{wang2022v2i}.
Identifying road lanes plays an essential role in understanding the road scene at all levels of autonomous driving, and many researchers around the world are developing and upgrading lane detection and tracking systems.

The Lane detection and tracking systems meet multiple challenges and must be developed with rich algorithms to overcome these issues and increase detection efficiency.
Therefore, careful testing and thorough evaluation of lane detection and tracking systems are essential.
Real-world application requirements should determine the specific performance criteria for a system \cite{xu2022accurate}.
In general terms, there are three key performance indicators (KPI) for lane detection and tracking system: efficiency, accuracy, and robustness. The efficiency of the lane detection system is satisfying real-time necessities with acceptable accuracy and low cost. The accuracy KPI measures if the system detects lanes with minor errors for straight and curved lanes. 
The lane detection accuracy KPI has been widely reviewed in the past, and considerable metrics can be found in the associated publications. However, the robustness KPI of the lane detection system, as detection under exposure to challenging situations, has not yet been sufficiently studied, and many challenging factors can affect the system performance, such as time and weather, illumination, traffic, road conditions, etc. \cite{xing2018advances}

This article addresses two main issues:
(i) presentation of publicly available datasets for lane detection and tracking systems, (ii) providing a new measurement on lane datasets based on the accuracy and robustness KPIs parameters using a new application.
This article covers an offline approach for testing algorithms in lane detection and tracking systems in autonomous driving based on their KPIs.

\subsection{Background}
In autonomous driving, lane detection is the foundation of many systems related to the lane, such as lane keeping assist system (LKAs), lane change warning system (LCWs), lane departure warning system (LDWs), etc.
Some successful enterprises, such as Tesla, have developed their lane detection products and obtained considerable accomplishments in research and real-world applications.
Nowadays, most people have accepted Tesla Autopilot for self-driving.
However, security researchers from Tencent have shown that three small stickers in the intersection can cause Tesla Autopilot to deviate into the wrong lane \cite{tencent2019experimental}.
Therefore, these products are frequently modified, extended, and replaced with new ones released quickly.

As lane markings are painted on the road for human visual perception, most mature lane detection products use vision-based algorithms.
However, some lane detection systems to achieve higher accuracy and meet various challenges use other sensors in addition to the camera, such as Light/Laser Detection and Ranging (LIDAR/LADAR), Global Positioning System (GPS), and Inertial Measurement Unit (IMU).
The highly accurate sensors such as LIDAR/LADAR are expensive and not available at all levels of all intelligent vehicles.

\subsection{Motivation \& Problem Domain}
High reliability in diverse working conditions is a critical challenge for lane detection systems.
Testing such systems in diverse conditions on actual vehicles is usually costly and sometimes even hazardous.
Hence, offline testing and evaluation of the lane detection and tracking systems are mandatory, including the open-loop approach using realistic datasets.

Although diverse datasets can be a driving force in research progress, because of the associated cost of generating datasets in this work area, those used in many of the solutions in the publications are kept private.
On the other hand, existing datasets for lane detection and tracking systems are limited in one or more signiﬁcant aspects, including a variety of road, lane, and line, different challenging scenarios, the richness of ground truth and annotation, etc.
This work supports researchers and developers in getting an overview of those datasets and their constituent scenarios. It guides the selection of available datasets and creates a platform for evaluating them.

\subsection{Research Target \& Research Questions}
The target of this work is to deliver a detailed overview of publicly available datasets and to provide a new measurement on datasets scenarios to support testing the accuracy and robustness of the algorithms in various conditions, which leads to two research questions as follows:\par
\hangindent=0.2cm RQ-1  What datasets are available to support testing for what 
\hangindent=1.35cm type of lane detection and tracking systems in autonomous driving?\par
\hangindent=0.2cm RQ-2  To what extent each dataset contains scenarios to
\hangindent=1.35cm challenge the accuracy and robustness KPIs of the lane detection systems?

\subsection{Contributions}
We cover 41 publicly datasets from previous datasets that are now available to recently published datasets.
We provide an intuitive comparison and propose a guideline for selecting datasets based on various perspectives.
We present a new measurement based on the lane KPIs parameters on these datasets.
To perform this measurement, we design and implement the Dataset Scenario Detector (DSD) application, which allows the analysis of large datasets \cite{DSD}.

\subsection{Scope and Limitations}
At first, we carefully perform a comprehensive survey to prepare a detailed overview of existing datasets supporting research and development of lane detection and tracking systems in autonomous driving. This work focuses mainly on realistic datasets that could be recognized using structured searches with two principal search engines (Google \& IEEE Xplore) and are available to researchers and developers.
In this paper, we have focused on the datasets explicitly collected for testing and evaluation of lane detection and tracking systems, not general autonomous driving datasets. 
The general autonomous driving datasets that contain the ground truth for the lane are presented in \cite{DSD}.

Then, we present a new measurement on the datasets based on their scenarios. These scenarios are selected and designed based on the accuracy and robustness KPIs parameters of lane detection systems.
This measurement is done automatically using the new DSD application, the limitations of which are discussed in Section IV.

\subsection{Structure of the Article}
The rest of the paper is organized as follows:
In Section II, the related work is presented.
Section III introduces the methodology.
Section IV describes the experiment details.
In Section V, the results are presented.
Section VI outlines the discussion. 
Finally, Section VII highlights the concluding remarks.

\section{Related Work}
Shirke \textit{et~al.} \cite{shirke2019lane} have reviewed eight datasets from public datasets available for lane detection area researchers.
Some of these datasets have been collected specifically to test and evaluate lane detection and tracking systems and others in general.
In \cite{kang2019test}, Kang \textit{et~al.} collect all the general datasets and simulation environments available for autonomous driving at different levels. This article, which is a complete survey of the datasets available up to the time of publication, examines the datasets in general and does not perform an in-depth analysis on the datasets.

Pan \textit{et~al.} in \cite{pan2018spatial} have introduced the CULane dataset, which is known as one of the most popular datasets in recent articles, and in which challenging scenes are manually annotated.
Recently, Zhang \textit{et~al.} \cite{zhang2021vil} have introduced a new lane dataset, which includes instance-level lane annotation to identify the line types and image annotations for detecting various scenarios.
They consider the superior feature of their dataset to have these annotations, which has led to the creation of quantitative performance evaluation metrics.

\section{Methodology}
\subsection{Investigation Methodology}
We develop a systematic method for exhaustively surveying the target area, in which two search engines Google and IEEE Xplore search engine are used.
The primary motivation for using the Google search engine is that descriptive websites usually accompany the dataset \cite{kang2019test}.
Also, each dataset usually comes with an article that introduces it and many articles that use it. Therefore, we use the IEEE Xplore search engine as the main reference for articles in this field.
Although the results of these two search engines overlapped in many cases, we found cases that were not present in the other.
To perform our survey, we use the two investigation frameworks:

1) \: \textbf{Google Search:}\par
\:\:\:1-1) \: Initial search for identification: To explore the most related dataset web pages in Google search, keywords such as "lane" and "dataset" are used. We examine the search results, which include 180 results. We found the most related dataset websites amongst the top 70, while after 120 results, nothing new related was discovered.\par
\:\:\:1-2) \: Systematic expansion among web pages: 
On some dataset web pages, references to other appropriate datasets are explicitly provided, thus suggesting more datasets that were not previously covered.\par
\:\:\:1-3) \: Collecting scientific publications for validation: 
At least one scientific journal publishes or uses each dataset. These publications are organized based on the datasets found in the first two steps.\par
\:\:\:1-4) \: Systematic expansion through publications: Among the publications collected in step 3, we search for new referenced datasets until no other datasets are found.\par

2) \: \textbf{IEEE Xplore Search:}\par
\:\:\:2-1) \: Initial search for identification: keywords such as “lane” and “detection” were used in the IEEE Xplore search engine to initialize exploring the most relevant articles. Hence, we ranked the search results based on relevance and found about 3200 results. We found the most relevant articles among the top 1700, while after 2400 results, nothing relevant was found.\par
\:\:\:2-2) \: Systematic expansion among publications: each publication refers to other related publications, sometimes from different publishers. We organized publications to specify new datasets referenced. This process continued until no other dataset was found.\par

As we proceed through the above steps, we select datasets that meet the following criteria:\par
$\bullet$ \: The dataset must have been used by at least one scientific publication as a lane dataset or it should contain the ground truth for the lanes.\par
$\bullet$ \: Data must be collected using real sensors on public roads, and datasets with artificial data from the virtual world will be removed.\par
$\bullet$ \: The camera sensor data as the principal data must be present in the dataset. The presence of data from other sensors alone is not acceptable.\par
$\bullet$ \: The dataset should be publicly available.

\subsection{Measurement Methodology}
We described the KPIs of a lane detection system as evaluation criteria, among which the accuracy and robustness KPIs depend on the data scenes.
The accuracy and robustness KPIs consist of various parameters that are described below.
These parameters are collected based on the cases reported in previous publications\cite{yoo2013gradient}, \cite{wang2022yolov5}, \cite{wang2019lane}, \cite{pizzati2019lane}, \cite{wang2020multitask}, \cite{pang2022fast}, \cite{ni2022improved}. \par
1) \: {\textit{Accuracy KPI Parameters}:}
Different features are determined and designed for specific roads at different levels of autonomous driving. For example, a lane departure warning system (Level 0, known as no automation) is designed to warn the driver on freeways and arterial roads, while a robotic taxi (Level 5, known as full automation) should work on all types of roads.
The type of lane and line that the system usually encounters on different roads also varies.
The accuracy of lane detection systems can be challenged in any of these conditions.
Therefore we consider three parameters for accuracy KPI as follows: \par
\:\:\:1-1) \: Road Type: Different types of roads have their own characteristics that affect the accuracy of lane detection systems, such as: highways (main, direct public road, especially a multi-lane, high-speed thoroughfare), secondary roads (these roads are secondary to the main arterial routes which are classified as primary roads and can be single carriageway or dual carriageways), urban roads (these tend to be called alleys, streets or boulevards) and rural roads (a narrow road, often consist of one lane in either direction separated by a centerline and usually do not contain the shoulder of the road).\par
\:\:\:1-2) \: Lane Type: The geometric coordinates of the road influence the detection of its lanes. Detecting curve lanes generally involves more challenges than straight lanes.\par
\:\:\:1-3) \: Line Type: Each line can be composed of different shapes, numbers, and colors; which each of them poses challenges in the accuracy of lane detection systems.\par
2) \: {\textit{Robustness KPI Parameters}:}
There are numerous challenges for lane detection and tracking systems that can be problematic in various applications and challenge the robustness of a system.
We classify these challenges as robustness KPI parameters as follows:\par 
\:\:\:2-1) \: Weather Conditions: Diverse weather conditions, such as clear, rainy, snowy, and foggy, create different challenges. For example, snowing and raining on the windshield, the movement of the wiper, the presence of snow and rain on road surface and side, and low visibility are some of these challenges.\par
\:\:\:2-2) \: Lighting Conditions: Depending on the illumination conditions, a vision-based method performs differently. Natural or artificial factors may cause illumination changes in road environments, such as time conditions, glare, and shadow.
The term glare refers to an immediate light source that can be seen to produce ring or star effects along the camera's length without any correction.
Glare light can blur the lines of the road surface.
Shadow in an image is created due to light blockage from an illumination source by the scene objects. Shadow is an unavoidable event in most frames; therefore, coping with it is an inevitable step in lane detection.
\par
\:\:\:2-3) \: Road Conditions: The poor quality of the road can be a severe challenge to any lane detection system.\par
\:\:\:2-4) \: Line Conditions: Worn, faded, and incomplete lines significantly impact their reliable detection.\par
\:\:\:2-5) \: Traffic Conditions: In traffic conditions, various vehicles on the road surface can cover the lane markers and disrupt the lane detection systems.\par
\:\:\:2-6) \: Road Surface Markings: Although lane markers are designed for visual recognition, roads have other elements with similar properties (i.e., crosswalks and traffic signs) that may reduce the detection quality of the lane detection systems.\par
\:\:\:2-7) \: Road Margins: Road margins challenge lane detection systems on roadside lanes. At the road borders, various scenarios occur, such as surface differences, guardrails along the road, obstacles on the sides of the road, etc.\par

\begin{figure*}[htbp]
\centerline{\includegraphics[scale=.480]{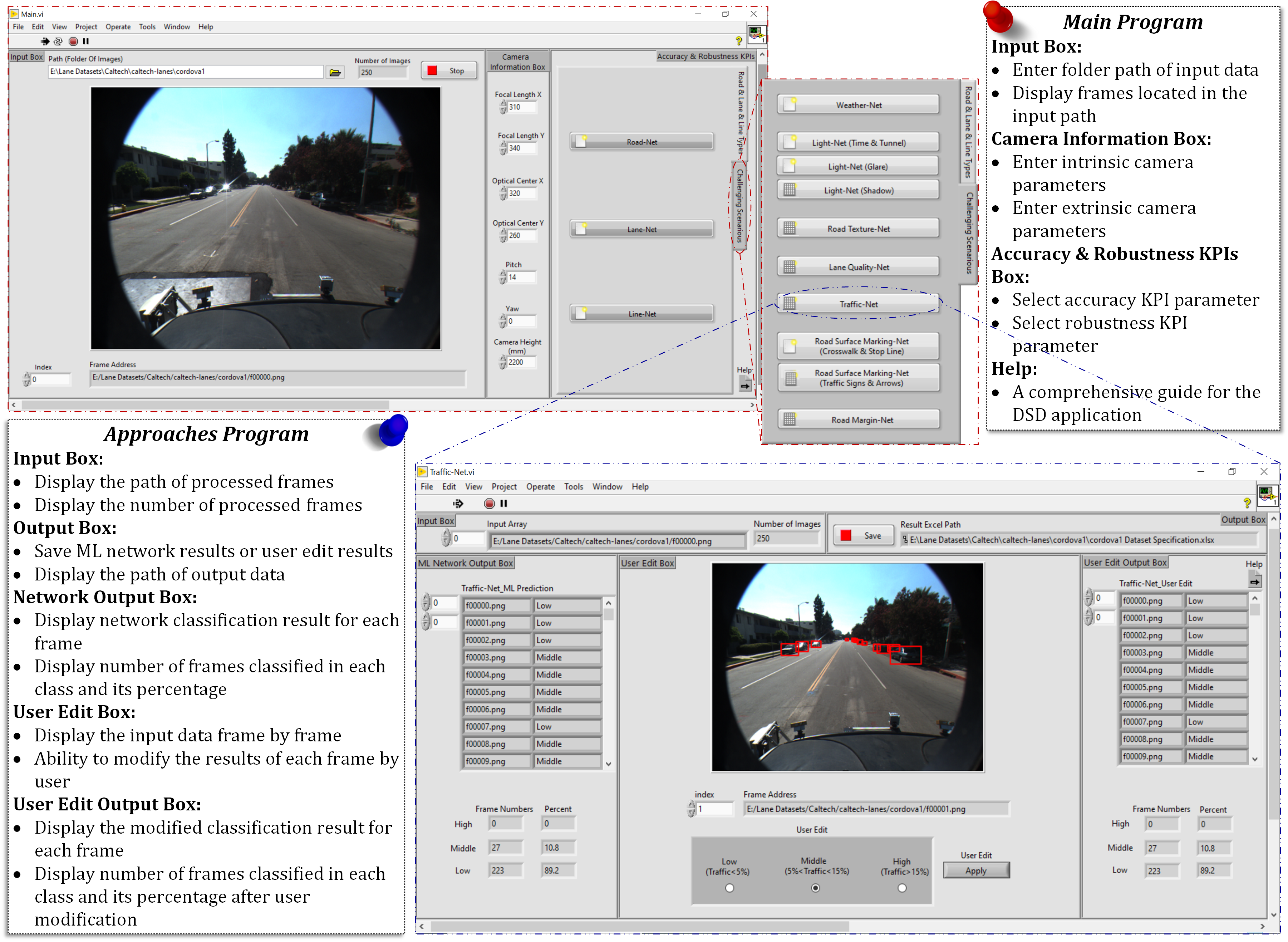}}
\caption{Datasets Scenario Detector Application Interface.}
\label{fig:1}
\end{figure*}

\begin{figure}[htbp]
\centerline{\includegraphics[scale=.6]{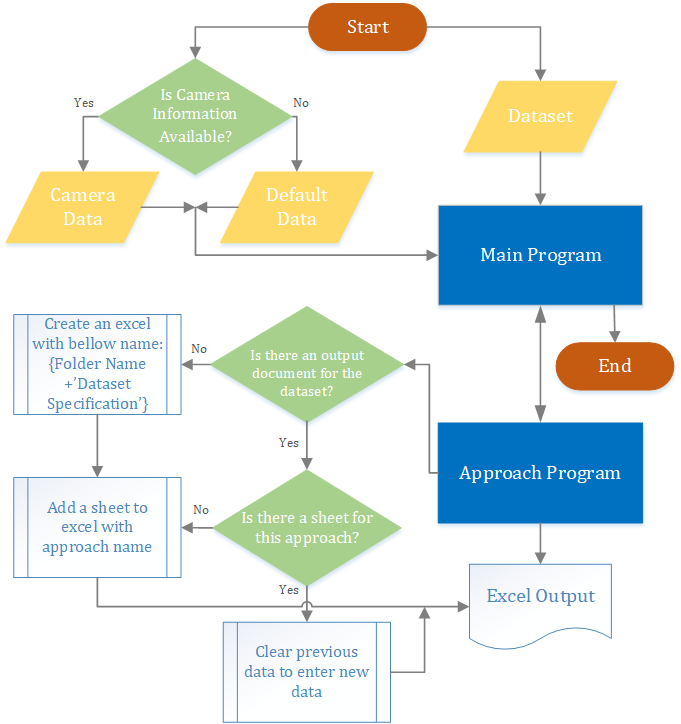}}
\caption{Datasets Scenario Detector Application Flowchart.}
\label{fig:2}
\end{figure}

Challenging the accuracy and robustness of lane detection systems is the core task of a lane dataset.
Each dataset includes different values of the introduced parameters according to the scenes it contains. Therefore, the ability to challenge the accuracy and robustness of lane detection systems by various datasets is entirely different due to the different values of these parameters. Despite the critical importance of the availability of this information for the testing and evaluation of lane detection systems, there are only a limited number of datasets that have published values for these parameters. This is due to the fact that the manual calculation of these parameters is a strenuous and time-intensive task.
To measure each of these parameters on the datasets, we propose an efficient application called the "Dataset Scenario Detector" (DSD) \cite{DSD}. The DSD assesses the presence of specific scenarios within each dataset, enabling accurate calculation of the lane detection system's accuracy and robustness KPIs. The DSD utilizes the G programming language for the development of its user interface, while the Python programming language is employed to implement the architecture of the machine learning algorithms.

Fig. 1 shows the user interface of the implemented DSD application. The DSD program consists of a main program (red dashed line) and a series of approach programs (blue dashed line).
These approach programs are designed to detect various scenarios and can be loaded from the main program.
Three approaches are related to accuracy KPI parameters, and ten approaches are related to robustness KPI parameters. 
In any approach program of the DSD application, the user can view the results of the scenario detection network for each frame, modify the outputs, view the modified outputs, and finally save the output data of the scenario detection network or the modified data.

The operational process of the DSD application is visually represented in Fig. 2, which displays a global flowchart.
In the main program, the intrinsic information (Optical Center and Focal Length) and extrinsic information (Pitch, Yaw, and Camera Installation Height) of the camera, if available, are inputted along with the dataset to improve computational accuracy in various approaches.
If intrinsic and extrinsic information is unavailable, the application utilizes the default camera data, which includes the data of the standard Caltech dataset \cite{Caltech}, displayed in the Camera Information Box in Fig. 1.
The main program provides access to the programs of all approaches, which utilize various networks to obtain the necessary measurements.
Within each approach program, the system stores the measurement results based on a predefined framework, as depicted in the flowchart shown in Fig. 2.

\newcolumntype{L}{>{\centering\arraybackslash}m{3.8cm}}
\begin{table*}[b!]
\caption{Technical Specification of DSD Application}
\begin{center}
\setlength{\tabcolsep}{4.8pt}
\begin{tabular}{|c|c|c|c|c|c|c|c|}
\hline
\multirow{2}{*}{\textbf{\textit{Program}}}&\multirow{2}{*}{\textbf{\textit{What tasks the}}}&\multirow{2}{*}{\textbf{\textit{what are the goals}}}&\multirow{2}{*}{\textbf{\textit{What is the type of}}}&\multicolumn{2}{|c|}{{\textbf{\textit{Speed}}}}&{{\textbf{\textit{What is the}}}}\\
\multirow{2}{*}{\textbf{\textit{}}}&\multirow{2}{*}{\textbf{\textit{program solves?}}}&\multirow{2}{*}{\textbf{\textit{of program?}}}&\multirow{2}{*}{\textbf{\textit{program output?}}}&\multicolumn{2}{|c|}{{\textbf{\textit{Comparison$^{\textbf{a}}$}}}}&{{\textbf{\textit{Accuracy of}}}}\\
\cline{5-6}
&&&&{\textbf{\textit{\scriptsize{DSD}}}}&{\textbf{\textit{\scriptsize{Trad.}}}}&{\textbf{\textit{program?$^{\textbf{b}}$}}}\\
\hline
\multirow{2}{*}{ \textbf{\textit{\textcolor{darkgray}{Main}}}}& \multicolumn{1}{m{3.8cm}|}{{\textbf{\textit{\textcolor{darkgray}{- Capture input data}}}}}& \multicolumn{1}{m{3.9cm}|}{\multirow{2}{*}{{\textbf{\textit{\textcolor{darkgray}{- Integration of all programs}}}}}}&\multirow{2}{*}{\textbf{\textit{\textcolor{darkgray}{---}}}}&\multirow{2}{*}{{\textbf{\textit{\textcolor{darkgray}{---}}}}}&\multirow{2}{*}{{\textbf{\textit{\textcolor{darkgray}{---}}}}}&\multirow{2}{*}{{\textbf{\textit{\textcolor{darkgray}{---}}}}}\\
& \multicolumn{1}{m{3.8cm}|}{{\textbf{\textit{\textcolor{darkgray}{- Link to approach programs}}}}}&&&&&\\
\hline
\textcolor{purple}{\multirow{2}{*}{\textbf{\textit{Road-Net}}}}&\multicolumn{1}{m{3.8cm}|}{\textcolor{purple}{\multirow{2}{*}{\textbf{\textit{- Identify type of road}}}}}& \multicolumn{1}{m{3.9cm}|}{\textcolor{purple}{\textbf{\textit{- Identify challenges related to}}}}&\multirow{2}{*}{\textcolor{purple}{\textbf{\textit{Frame Base}}}}&\multirow{2}{*}{\textcolor{purple}{\textbf{{864}}}}&\multirow{2}{*}{\textcolor{purple}{\textbf{{15}}}}&\multirow{2}{*}{\textcolor{purple}{\textbf{{92.8}}}}\\
&& \multicolumn{1}{m{3.8cm}|}{\textbf{\textit{\textcolor{purple}{various road environment}}}}&&&&\\
\hline
\multirow{2}{*}{\textbf{\textit{\textcolor{purple}{Lane-Net}}}}&\multicolumn{1}{m{3.8cm}|}{\textcolor{purple}{\multirow{2}{*}{\textbf{\textit{- Identify type of road curvature}}}}}&\multicolumn{1}{m{3.9cm}|}{\textcolor{purple}{\multirow{2}{*}{\textbf{\textit{- Identify type of lanes curvature}}}}}&\multirow{2}{*}{\textcolor{purple}{{\textbf{\textit{Frame Base}}}}}&\multirow{2}{*}{\textcolor{purple}{\textbf{{112}}}}&\textcolor{purple}{\multirow{2}{*}{\textbf{{9}}}}&\textcolor{purple}{\multirow{2}{*}{\textbf{{89.9}}}}\\
&&&&&&\\
\hline
\multirow{2}{*}{\textbf{\textit{\textcolor{purple}{Line-Net}}}}&\multicolumn{1}{m{3.8cm}|}{\textcolor{purple}{\multirow{2}{*}{\textbf{\textit{- Identify type of lines}}}}}&\multicolumn{1}{m{3.9cm}|}{\textcolor{purple}{\multirow{2}{*}{\textbf{\textit{- Identify type of lines}}}}}&\multirow{2}{*}{\textcolor{purple}{\textbf{\textit{Instance Base}}}}&\multirow{2}{*}{\textcolor{purple}{\textbf{{106}}}}&\multirow{2}{*}{\textcolor{purple}{\textbf{{4}}}}&\multirow{2}{*}{\textcolor{purple}{\textbf{{91.3}}}}\\
&&&&&&\\
\hline
\multirow{2}{*}{\textbf{\textit{\textcolor{BlueViolet}{Weather-Net}}}}&\multicolumn{1}{m{3.8cm}|}{\textbf{\textit{\textcolor{BlueViolet}{- Identify type of weather}}}}&\multicolumn{1}{m{3.9cm}|}{\textbf{\textit{\textcolor{BlueViolet}{- Identify challenges related to}}}}&\multirow{2}{*}{\textbf{\textit{\textcolor{BlueViolet}{Frame Base}}}}&\multirow{2}{*}{\textbf{\textcolor{BlueViolet}{619}}}&\multirow{2}{*}{\textbf{\textcolor{BlueViolet}{13}}}&\multirow{2}{*}{\textbf{\textcolor{BlueViolet}{90.2}}}\\
&\multicolumn{1}{m{3.8cm}|}{\textbf{\textit{\textcolor{BlueViolet}{conditions}}}}&\multicolumn{1}{m{3.9cm}|}{\textbf{\textit{\textcolor{BlueViolet}{various weather conditions}}}}&&&&\\
\hline
{\textbf{\textit{\textcolor{BlueViolet}{Light-Net}}}}&\multicolumn{1}{m{3.8cm}|}{\textbf{\textit{\textcolor{BlueViolet}{- Identify type of global lighting}}}}&\multicolumn{1}{m{3.9cm}|}{\textbf{\textit{\textcolor{BlueViolet}{- Identify challenges related to}}}}&\multirow{2}{*}{\textbf{\textit{\textcolor{BlueViolet}{Frame Base}}}}&\multirow{2}{*}{\textbf{\textcolor{BlueViolet}{866}}}&\multirow{2}{*}{\textbf{\textcolor{BlueViolet}{12}}}&\multirow{2}{*}{\textbf{\textcolor{BlueViolet}{94.5}}}\\
{\textbf{\textit{\textcolor{BlueViolet}{(Time \& Tunnel)}}}}&\multicolumn{1}{m{3.8cm}|}{\textbf{\textit{\textcolor{BlueViolet}{condition}}}}&\multicolumn{1}{m{3.9cm}|}{\textbf{\textit{\textcolor{BlueViolet}{various global lighting condition}}}}&&&&\\
\hline
{\textbf{\textit{\textcolor{BlueViolet}{Light-Net}}}}&\multicolumn{1}{m{3.8cm}|}{\multirow{2}{*}{\textbf{\textit{\textcolor{BlueViolet}{- Detect presence of glare light}}}}}&\multicolumn{1}{m{3.9cm}|}{\textbf{\textit{\textcolor{BlueViolet}{- Identify challenges related to}}}}&\multirow{2}{*}{\textbf{\textit{\textcolor{BlueViolet}{Frame Base}}}}&\multirow{2}{*}{\textbf{\textcolor{BlueViolet}{871}}}&\multirow{2}{*}{\textbf{\textcolor{BlueViolet}{10}}}&\multirow{2}{*}{\textbf{\textcolor{BlueViolet}{81.6}}}\\
{\textbf{\textit{\textcolor{BlueViolet}{(Glare)}}}}&&\multicolumn{1}{m{3.9cm}|}{\textbf{\textit{\textcolor{BlueViolet}{glare light}}}}&&&&\\
\hline
{\textbf{\textit{\textcolor{BlueViolet}{Light-Net}}}}&\multicolumn{1}{m{3.8cm}|}{\multirow{2}{*}{\textbf{\textit{\textcolor{BlueViolet}{- Determine shadow coverage}}}}}&\multicolumn{1}{m{3.9cm}|}{\multirow{2}{*}{\textbf{\textit{\textcolor{BlueViolet}{- Determine shadow coverage}}}}}&\multirow{2}{*}{\textbf{\textit{\textcolor{BlueViolet}{Pixel Base}}}}&\multirow{2}{*}{\textbf{\textcolor{BlueViolet}{127}}}&\multirow{2}{*}{\textbf{\textcolor{BlueViolet}{0.28}}}&\multirow{2}{*}{\textbf{\textcolor{BlueViolet}{92.3}}}\\
{\textbf{\textit{\textcolor{BlueViolet}{(Shadow)}}}}&&&&&&\\
\hline
\multirow{2}{*}{\textbf{\textit{\textcolor{BlueViolet}{RoadTexture-Net}}}}&\multicolumn{1}{m{3.8cm}|}{\multirow{2}{*}{\textbf{\textit{\textcolor{BlueViolet}{- Determine road crack coverage}}}}}&\multicolumn{1}{m{3.9cm}|}{\multirow{2}{*}{\textbf{\textit{\textcolor{BlueViolet}{- Identify quality of road texture}}}}}&\multirow{2}{*}{\textbf{\textit{\textcolor{BlueViolet}{Pixel Base}}}}&\multirow{2}{*}{\textbf{\textcolor{BlueViolet}{141}}}&\multirow{2}{*}{\textbf{\textcolor{BlueViolet}{0.31}}}&\multirow{2}{*}{\textbf{\textcolor{BlueViolet}{82.7}}}\\
&&&&&&\\
\hline
\multirow{2}{*}{\textbf{\textit{\textcolor{BlueViolet}{LineQuality-Net}}}}&\multicolumn{1}{m{3.8cm}|}{\textbf{\textit{\textcolor{BlueViolet}{- Determine level of lines}}}}&\multicolumn{1}{m{3.9cm}|}{\multirow{2}{*}{\textbf{\textit{\textcolor{BlueViolet}{- Identify quality of lane lines}}}}}&\multirow{2}{*}{\textbf{\textit{\textcolor{BlueViolet}{Pixel Base}}}}&\multirow{2}{*}{\textbf{\textcolor{BlueViolet}{115}}}&\multirow{2}{*}{\textbf{\textcolor{BlueViolet}{---}}}&\multirow{2}{*}{\textbf{\textcolor{BlueViolet}{---}}}\\
&\multicolumn{1}{m{3.8cm}|}{\textbf{\textit{\textcolor{BlueViolet}{brightness}}}}&&&&&\\
\hline
\multirow{2}{*}{\textbf{\textit{\textcolor{BlueViolet}{Traffic-Net}}}}&\multicolumn{1}{m{3.8cm}|}{\multirow{2}{*}{\textbf{\textit{\textcolor{BlueViolet}{- Determine volume of traffic}}}}}&\multicolumn{1}{m{3.9cm}|}{\textbf{\textit{\textcolor{BlueViolet}{- Determine rate of lane line}}}}&\multirow{2}{*}{\textbf{\textit{\textcolor{BlueViolet}{Pixel Base}}}}&\multirow{2}{*}{\textbf{\textcolor{BlueViolet}{98}}}&\multirow{2}{*}{\textbf{\textcolor{BlueViolet}{0.19}}}&\multirow{2}{*}{\textbf{\textcolor{BlueViolet}{90.7}}}\\                                                                   
&&\multicolumn{1}{m{3.9cm}|}{\textbf{\textit{\textcolor{BlueViolet}{blockage}}}}&&&&\\
\hline
{\textbf{\textit{\textcolor{BlueViolet}{RoadSurfaceMarking-Net}}}}&\multicolumn{1}{m{3.8cm}|}{\multirow{2}{*}{\textbf{\textit{\textcolor{BlueViolet}{- Detect presence of crosswalk}}}}}&\multicolumn{1}{m{3.9cm}|}{{\textbf{\textit{\textcolor{BlueViolet}{- Detect presence of line-like}}}}}&\multirow{2}{*}{\textbf{\textit{\textcolor{BlueViolet}{Frame Base}}}}&\multirow{2}{*}{\textbf{\textcolor{BlueViolet}{221}}}&\multirow{2}{*}{\textbf{\textcolor{BlueViolet}{17}}}&\multirow{2}{*}{\textbf{\textcolor{BlueViolet}{89.8}}}\\
{\textbf{\textit{\textcolor{BlueViolet}{(Crosswalk)}}}}&&\multicolumn{1}{m{3.9cm}|}{\textbf{\textit{\textcolor{BlueViolet}{markers on road}}}}&&&&\\
\hline
\textbf{\textit{\textcolor{BlueViolet}{RoadSurfaceMarking-Net}}}&\multicolumn{1}{m{3.8cm}|}{\textbf{\textit{\textcolor{BlueViolet}{- Determine number of road}}}}&\multicolumn{1}{m{3.9cm}|}{\textbf{\textit{\textcolor{BlueViolet}{- Detect presence of line-like}}}}&\multirow{2}{*}{\textbf{\textit{\textcolor{BlueViolet}{Instance Base}}}}&\multirow{2}{*}{\textbf{\textcolor{BlueViolet}{119}}}&\multirow{2}{*}{\textbf{\textcolor{BlueViolet}{15}}}&\multirow{2}{*}{\textbf{\textcolor{BlueViolet}{86.4}}}\\
\textbf{\textit{\textcolor{BlueViolet}{(TrafficSigns \& Arrows)}}}&\multicolumn{1}{m{3.8cm}|}{\textbf{\textit{\textcolor{BlueViolet}{surface signs}}}}&\multicolumn{1}{m{3.9cm}|}{\textbf{\textit{\textcolor{BlueViolet}{markers on road}}}}&&&&\\
\hline
\multirow{2}{*}{\textbf{\textit{\textcolor{BlueViolet}{RoadMargin-Net}}}}&\multicolumn{1}{m{3.8cm}|}{\textbf{\textit{\textcolor{BlueViolet}{- Detect presence of road}}}}&\multicolumn{1}{m{3.9cm}|}{\textbf{\textit{\textcolor{BlueViolet}{- Identify challenges related to}}}}&\multirow{2}{*}{\textbf{\textit{\textcolor{BlueViolet}{Instance Base}}}}&\multirow{2}{*}{\textbf{\textcolor{BlueViolet}{109}}}&\multirow{2}{*}{\textbf{\textcolor{BlueViolet}{8}}}&\multirow{2}{*}{\textbf{\textcolor{BlueViolet}{83.1}}}\\
&\multicolumn{1}{m{3.8cm}|}{\textbf{\textit{\textcolor{BlueViolet}{margin}}}}&\multicolumn{1}{m{3.9cm}|}{\textbf{\textit{\textcolor{BlueViolet}{road margin}}}}&&&&\\ 
\hline
\multicolumn{8}{l}{\multirow{2}{*}{{$^{\textbf{a}}$Speed = Frame/Minute.}}\quad \quad \quad \quad \quad \quad{\multirow{2}{*}{{$^{\textbf{b}}$Accuracy (Frame Based Methods) = (Number of Correct Frame Predictions)/(Total Number of Frames),}}} \:  \quad \quad \quad}\\ 
\multicolumn{8}{l}{\multirow{2}{*}{{Accuracy (Instance Based Methods) = (Number of Correct Instance Predictions)/(Total Number of Instances),}}\quad \quad\quad \quad \quad}{\multirow{2}{*}{{Accuracy (Pixel Based Method) = }}}\\ 
\multicolumn{8}{l}{\multirow{2}{*}{{$\frac{\textbf{{1}}}{\textbf{{50}}}\boldsymbol{\Sigma}_{\textbf{frame(50)}}$(Number of Correct Pixel Predictions)/(Total Number of Pixels)}}\quad \quad\quad \quad \quad}\\
\end{tabular}
\label{tabel:1}
\end{center}
\end{table*}

The technical details of the DSD application are presented in Table I. The accuracy KPI parameters are highlighted with red color in Table I, while the robustness KPI parameters are highlighted with blue color. This table outlines the design goals and specific tasks performed by each approach in this version of the application. While there might be slight differences between the tasks performed and the goals set, the measurements largely align with the determination of KPI parameters. Additionally, Table I presents the type of measurement performed by each approach. Approaches that assign a label to the entire frame are categorized as Frame-Based approaches. Approaches that determine the percentage contribution of certain pixels in the image are classified as Pixel-Based approaches. Lastly, approaches designed to determine the number of a specific target in the image are considered Instance-Based.
To conduct an overall evaluation of the speed and accuracy of measurement across various approaches, we prepared a dataset comprising 1,000 images randomly selected from the DSDLDE \cite{DSDLDE}, TuSimple \cite{TUsimple}, and TROM \cite{TROM} datasets. Subsequently, we run the programs corresponding to the various approaches on this dataset.
To provide a relative comparison with the traditional method, we manually label the test dataset and report its speed in Table I (for the Pixel-Based approaches, we randomly select and manually label 50 images).
The execution times and accuracy of each approach program on this test dataset are reported in Table I.

The main building block of each approach program is the scenario detection network. In the following, we explain the architecture of each of these networks.

1) {\textit{Road-Net}:} 
This network classifies road type in each frame into four classes include: highway, secondary, urban and rural road.
Our method consists of a convolutional neural network (CNN) with the ResNet50 architecture \cite{he2016deep} that provides excellent accuracy and computational speed for various classification tasks.
Our network comes with a global average pooling layer and a fully connected layers with 128 nodes activated by the Relu function.
In the last layer, it is accompanied by a dense output layer with four neurons that are activated based on the softmax function.

2) {\textit{Lane-Net}:} 
The Lane-Net classifies road lanes into two general groups, straight lanes and curve lanes, based on geometric conditions.
In \cite{10137425}, we present an efficient network that detects the lane and road area pixels with a high accuracy. Our network includes an encoder and two subsequent decoders. The encoder consists of a backbone network based on the ResNet34 \cite{he2016deep} to extract the input image features and a neck network consisting of an improved Feature Pyramid Network (FPN) \cite{lin2017feature} modules to combine the created features.
The decoder sections consist of three upsampling steps with the Nearest Interpolation method. Then we transform the lane and road pixels from $(u^i, v^i)$ in the image view to $(x^i, y^i)$ in the bird's eye view. Finally, we try to fit a central line to the road area pixels. We intend to equate the curvature and heading angle of the road in line with the equation below:
\begin{equation}
\label{Loss_total}
f(\textit{\textbf{a}};x) = a_0+a_1 x+a_2 x^2+...+a_m x^m
\end{equation}
where \textit{\textbf{a}}=${[a_0, a_1, ..., a_m]}$ represents the polynomial parameters; and $m$ is the polynomial order set to 3.
In \cite{10137425}, we designed a cost function with two components. In one component, we fit the pixels of the road area to a center line. 
This equation was developed based on the total distance from each point in the road surface to the corresponding central line.
Minimizing the cost function helps to find the optimal polynomial parameters \textit{\textbf{a}} so that the output model can best represent the pixels in the road area.
Based on the obtained value for \textit{\textbf{a}}, the approach determines the class type as follows:
\begin{equation}
{\textit{Class =}}
\begin{cases}
\textit{Straight} \:\:\:\:\:  {\textit{if $-0.05<a_\textit{2} \: \textit{\&} \:a_\textit{3}<0.05$}}\\
{\textit{Curve}} \:\:\:\:\:\:\:  {\textit{else}}  
\end {cases}
\end{equation}

3) {\textit{Line-Net}:} 
The line-net approach classifies the lines into the double, single, and unknown classes in terms of number, dash and solid in terms of type, and white and yellow in terms of color.
In \cite{pizzati2019lane}, the authors present a deep-learning method for lane line detection and classification based on two cascaded neural networks (NN).
This method is composed of two main steps. The first step uses a CNN for lane boundary instance segmentation. Then, it extracts a descriptor for each detected lane boundary and processes it with a second CNN. 
The line-net approach uses the method presented in \cite{10137425} which was introduced in the lane-net approach, to identify lines, and the method described in \cite{pizzati2019lane} to classify lines, Fig. 3.\par

4) {\textit{Weather-Net}:} 
In \cite{ibrahim2019weathernet}, the WeatherNet framework is presented for the detection and mapping of weather and visual conditions from single images, relying on deep learning and computer vision.
Taking inspiration from this framework, we employ two distinct deep convolutional neural networks (CNNs) based on the ResNet50 architecture to extract mixed weather conditions within an integrated system.
These networks come with a global average pooling layer and two fully connected layers with 64 nodes activated by the Relu function.
Furthermore, one of the models includes three neurons in the dense output layer for classification in clear, rainy, and snowy classes that are activated by the softmax function.
Another model in the output layer includes a neuron activated by the sigmoid function for classification into foggy or non-foggy classes.

5) {\textit{Light-Net (Time \& Tunnel)}:} 
This network investigates global illumination changes in the image and classifies them into the day, night, dawn/dusk, and tunnel classes.
It uses the ResNet101 architecture, accompanied by one global average pooling layer, one fully connected layer with 128 nodes activated by a Relu function, and one dense output layer with four neurons activated based on a softmax function.

\begin{figure*}[t]
\centerline{\includegraphics[scale=.55]{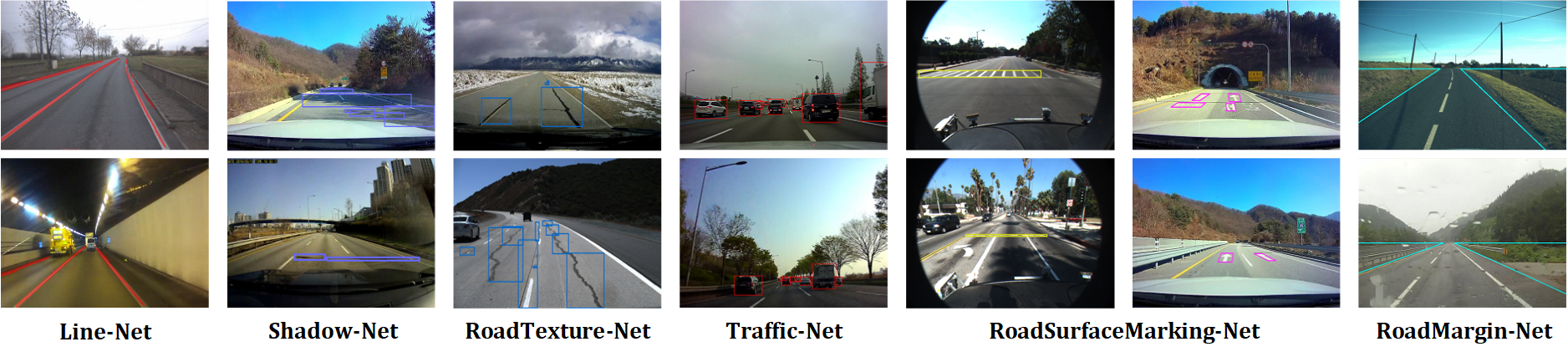}}
\caption{Object Detection in Different Approach of DSD Application.}
\label{fig:3}
\end{figure*}

6) {\textit{Light-Net (Glare)}:} 
As another visual classifier for illumination changes, this approach has almost the same architecture as the introduced network in the previous approach.
The difference between the architecture of this network and the previous one is in the output layer. 
The output layer of this network consists of a single neuron that is activated based on a sigmoid function.
This network produces a binary output that classifies the images into the glare and non-glare classes.\par

7) {\textit{Light-Net (Shadow)}:} 
In \cite{mohajerani2019shadow}, a robust shadow detection algorithm (CPAdv-Net) is proposed to identify shadow pixels in each frame. 
CPAdv-Net has a similar architecture to the well-known U-Net \cite{ronneberger2015u} architecture, which consists of two main parts, contracting and expanding.
An extremely dense and deep feature map is encoded by the contracting part based on the semantic features of the input image.
These components represent the essential shadow features in a frame.
Shadow masks are generated by upsampling these features and gradually generating an output mask with the same size as the input frame.
This is done via the expanding part, which is the decoder path of the network.
This approach uses CPAdv-Net architecture to detect shadow pixels in image, Fig. 3. Finally, based on the number of shadow pixels in the image, it classifies each frame into three classes as follows:
\begin{equation}
{\textit{Class =}}
\begin{cases}
\textit{low} \:\:\:\:\:\:\:\:\:\:   {{{\textit{if \:\:$\frac{\textit{\#} \textit{Pixel}_{\textit{Shadow}}}{\textit{\#} \textit{Pixel}_{\textit{Image}}}\leq0.02$}}}}\\
{\textit{middle}} \:\:\:\:\:\:\:  {{{\textit{if \:\:$0.02<\frac{\textit{\#} \textit{Pixel}_{\textit{Shadow}}}{\textit{\#} \textit{Pixel}_{\textit{Image}}}\leq0.06$}}}}\\
\textit{high} \:\:\:\:\:\:\:\:\:\:   {{{\textit{if \:\:$\frac{\textit{\#} \textit{Pixel}_{\textit{Shadow}}}{\textit{\#} \textit{Pixel}_{\textit{Image}}}>0.06$}}}}
\end {cases}
\end{equation}

8) {\textit{RoadTexture-Net}:} 
In this approach, road quality is classified into three classes: good, middle, and poor, by determining the percentage of road defects.
In \cite{ai2018automatic}, a network is proposed to automatically detect pavement cracks at the pixel level.
The network combines a probabilistic generative model (PGM) based method for creating probability maps using pixel intensity information and a support vector machine (SVM) based method for creating probability maps using multiscale neighborhood data.
We use this network to detect road crack pixels in our approach, Fig. 3.
Also, we employ the method presented in \cite{10137425}, which was explained in the Lane-Net approach, for the detection of road surface pixels. By calculating the ratio of road defect pixels to all road surface pixels, the road quality is classified into three classes, as follows:
\begin{equation}
{\textit{Class =}}
\begin{cases}
\textit{good} \:\:\:\:\:\:\:\:\:\:   {{{\textit{if \:\:$\frac{\textit{\#} \textit{Pixel}_{\textit{Crack}}}{\textit{\#} \textit{Pixel}_{\textit{Road}}}\leq0.01$}}}}\\
{\textit{middle}} \:\:\:\:\:\:\:  {{{\textit{if \:\:$0.01<\frac{\textit{\#} \textit{Pixel}_{\textit{Crack}}}{\textit{\#} \textit{Pixel}_{\textit{Road}}}\leq0.03$}}}}\\
\textit{poor} \:\:\:\:\:\:\:\:\:\:   {{{\textit{if \:\:$\frac{\textit{\#} \textit{Pixel}_{\textit{Crack}}}{\textit{\#} \textit{Pixel}_{\textit{Road}}}>0.03$}}}}
\end {cases}
\end{equation}

9) {\textit{LineQuality-Net}:} 
Despite the importance of this issue, there is no extensive study to identify the line quality. 
In this section, we introduce an innovative method that will measure the quality of the lane lines according to their visual properties.
In this method, initially, the pixels associated with road and lane lines are determined using the method introduced in \cite{10137425}, which was explained in the Lane-Net approach.
Then we calculate the luminosity value for each pixel belonging to the road and line as follows:
\begin{equation}
L=0.299R + 0.587G + 0.114B
\end{equation}
where R, G, and B indicate red, green, and blue intensity. Then the ratio of the luminosity average of the pixels belonging to the lines to the luminosity average of the pixels belonging to the road surface is calculated as follows:
\begin{equation}
\textit{L-rate}=\frac{ \sum\limits_{\textit{P} \in \textit{Line}} L_{P} }{ \sum\limits_{\textit{P} \in \textit{Road}} L_{P}}
\end{equation}

Finally, by comparing the L-rate value with the two predefined thresholds, this network classifies lines quality into three classes as follows:
\begin{equation}
{\textit{Class =}}
\begin{cases}
\textit{good} \:\:\:\:\:\:\:\:\:\:   {{{\textit{if \:\:$\textit{L-rate}\ge1.65$}}}}\\
{\textit{middle}} \:\:\:\:\:\:  {{{\textit{if \:\:$1.25\le\textit{L-rate}<1.65$}}}}\\
\textit{poor} \:\:\:\:\:\:\:\:\:\:   {{{\textit{if \:\:$\textit{L-rate}<1.25$}}}}
\end {cases}
\end{equation}
 
10) {\textit{Traffic-Net}:} 
This approach employs the method presented in \cite{wu2022yolop} to detect vehicles on the road surface.
This method utilizes an encoder and a decoder to solve this specific task. 
The encoder part consists of a backbone network and a neck network. The backbone network utilizes CSPDarknet \cite{wang2021scaled}, which effectively addresses the issue of gradient duplication during optimization. It also supports feature propagation and reuse, resulting in a reduction of parameters and calculations. The neck network is composed of the Spatial Pyramid Pooling (SPP) network \cite{he2015spatial} and the Feature Pyramid Network (FPN) network \cite{lin2017feature}.
For the decoder, it adjusts an anchor-based multi-scale detection method.
In the beginning, it uses a bottom-up feature pyramid network called Path Aggregation Network (PAN) \cite{liu2018path}. Feature Pyramid Networks transfer semantic features from top to bottom, whereas PANs transfer positioning features from bottom to top.
In the PAN, the multi-scale fusion feature maps are used for detection in such a way that they are combined to achieve a better feature fusion effect. Three previous anchors with different aspect ratios will be assigned to each grid of the multi-scale feature map. 
This network predicts the offset of position, scaling of height and width, the probability of each category, and the confidence of the prediction, Fig. 3.
This approach calculates the percent of pixels occupied by vehicles in the image and classifies traffic volume into three classes as follows:
\begin{equation}
{\textit{Class =}}
\begin{cases}
\textit{low} \:\:\:\:\:\:\:\:\:\:\:\:     {{{\textit{if \:\:$\frac{\textit{\#} \textit{Pixel}_{\textit{Vahicle}}}{\textit{\#} \textit{Pixel}_{\textit{Image}}}\le0.05$}}}}\\
{\textit{middle}} \:\:\:\:\:\:  {{{\textit{if \:\:$0.05<\frac{\textit{\#} \textit{Pixel}_{\textit{Vahicle}}}{\textit{\#} \textit{Pixel}_{\textit{Image}}}\le0.15$}}}}\\
\textit{high} \:\:\:\:\:\:\:\:\:\:   {{{\textit{if \:\:$\frac{\textit{\#} \textit{Pixel}_{\textit{Vahicle}}}{\textit{\#} \textit{Pixel}_{\textit{Image}}}>0.15$}}}}
\end {cases}
\end{equation}

11) {\textit{RoadSurfaceMarking-Net (Crosswalk)}:}
In this approach, the DSD application checks for the presence or absence of a pedestrian lane in each frame and determines it, Fig. 3.
This approach uses the method introduced in \cite{malbog2019mask} to identify scenes with these road marking elements.
In \cite{malbog2019mask}, a Mask Region-Based CNN is applied for object identification.
The Mask R-CNN adopts a two step process. 
First, using the feature maps created by ResNet-101, the Region Proposed Network (RPN) generates the Region of Interest (ROI).
Then, following the region proposal network, the fully convolutional network receives the related properties and applies them to the target's classification and segmentation.

12) {\textit{RoadSurfaceMarking-Net (TrafficSigns \& Arrows)}:}
The DSD application can detect these elements and specify their number per frame, Fig. 3.
This approach uses the method provided in \cite{bailo2017robust} to identify these markers.
At first, it selects the Region of Interest from the frame by the vanishing point estimation method \cite{kong2010general}.
Secondly, it extracts sign proposals by finding Maximally Stable Extremal Regions (MSERs) \cite{matas2004robust} from the interested area.
Thirdly, the method filters out false positives by a shallow CNN.
Finally, the neural network outputs classified as road signs are counted in each frame.\par

13) {\textit{RoadMargin-Net}:}
For this approach, we designed a new method to determine the presence or absence of the road margin on the left and right sides of the images.
In this method, firstly, two Regions of Interest (ROIs) are acquired in each frame.
These areas contain pixels between the drivable area and the image border, Fig. 3.
We employ the method introduced in \cite{10137425}, explained in the Lane-Net approach, to obtain the drivable area.
Subsequently, the pixels of the ROIs are determined using the proposed method outlined in Algorithm 1.
Finally, the ROIs obtained in the frame are classified into the margin or non-margin classes using the ResNet50 network.
Alongside this network, a global average pooling layer and a fully connected layer with 128 nodes activated by the ReLU function have been employed. 
For this purpose, each of the obtained ROI regions is given one by one to the network, where a binary output is provided by the output layer of the network based on the sigmoid functions applied to a single neuron.

\SetKwComment{Comment}{/* }{ */}
\RestyleAlgo{ruled}
\newcommand{\blank}[1]{\hspace*{#1}}
\begin{algorithm}
\fontsize{9pt}{10pt}\selectfont
\caption{Determine ROIs for RoadMargin-Net}\label{alg:two}
\SetKwInOut{Input}{Input}
\SetKwInOut{Output}{Output}
\Input{$\textit{Image; Road Area Pixels}$}
\Output{$ROI1:[A_1,B_1,C_1], ROI2:[A_2,B_2,C_2]$}
\hrulefill

$1:\:\:\:S:(h, w) \gets \textit{size of Image}$\;
$2:\:\:\:D:[[x_1,y_1],[x_2,y_2],...,[x_n,y_n]] \gets \textit{road pixels}$\;
$3:\:\:\:\textit{Find the minimum value of x in D and set it as $x_{min}$}$\;
$4:\:\:\:\textit{Among the members of the list D with the first}$
$\blank{0.55cm}\textit{parameter equal to $x_{min}$ find the minimum and}$
$\blank{0.55cm}\textit{maximum values of y and set them as $y_{min(x_{min})}$}$
$\blank{0.55cm}\textit{and $y_{max(x_{min})}$}$\;
$5:\:\:\:\textit{Find the minimum and maximum values of y in the}$
$\blank{0.55cm}\textit{D list and set them as $y_{min}$ and $y_{max}$}$\;
$6:\:\:\:\textit{Among the members of the list D with the second}$
$\blank{0.55cm}\textit{parameter equal to $y_{min}$ find the minimum value of}$
$\blank{0.55cm}\textit{x and set it as $x_{(y_{min})}$}$\;
$7:\:\:\:\textit{Among the members of the list D with the second}$
$\blank{0.55cm}\textit{parameter equal to $y_{max}$ find the minimum value of}$
$\blank{0.55cm}\textit{x and set it as $x_{(y_{max})}$}$\;
$8:\:\:\:A_1 \gets (x_{min},0)\:\:\:\:\:\:\:\:\:\:\:\:\:\:\:\:\:\:\:\:\:A_2 \gets (x_{min},w)$
$\blank{0.55cm}B_1\gets(x_{min},y_{min(x_{min})})\:B_2\gets(x_{min},y_{max(x_{min})})$
$\blank{0.55cm}T_1 \gets  (x_{(y_{min})},y_{min})\:\:\:\:\:\:\:\:\:T_2 \gets  (x_{(y_{max})},y_{max})$\;
$9:\:\:\:\textit{Get the line passing through two points $B_1$ and $T_1$}$
$\blank{0.55cm}\textit{and consider the point where it meets the south or}$
$\blank{0.55cm}\textit{west edge of the image as point $C_1$}$\;
$10:\:\:\:\textit{Get the line passing through two points $B_2$ and $T_2$}$
$\blank{0.55cm}\textit{and consider the point where it meets the south or}$
$\blank{0.55cm}\textit{east edge of the image as point $C_2$}$\;
\end{algorithm}

\section{Experiments}
\subsection{Implementation Details}
The user interface of the DSD application is implemented using the LabVIEW software, which employs the G language.
The scenarios detection networks, as principal constructing parts of any approaches in the DSD application, are implemented using the Python language.
Our tests were conducted on a computer featuring an Intel Core i7-8565U processor running at 1.8GHz, with 8GB of RAM. The operating system used was Windows 10 Pro.\par
In some approaches, we use the ResNet models as accurate classifiers. 
These networks are trained based on the backward propagation of errors with a batch size of 8, Adam optimizer, and an initial learning rate of 0.001. They are trained for 50 training cycles.

In order to train and test different networks, we labeled more than 100,000 street view images from the Caltech\cite{Caltech}, ROMA\cite{ROMA}, Road Marking\cite{RoadMarking}, KITTI\cite{kitti}, iROAD\cite{iROADS}, JUJU1006s\cite{juju}, DSDLDE\cite{DSDLDE}, and TROM\cite{TROM} datasets.
The input frame size for the proposed networks has been changed to (128$\times$224$\times$3), encompassing both training and test frames.

\subsection{Measurement Validation}
The core of DSD application approaches is composed of the networks explained in the previous section.
In this section, experiments are performed to verify the accuracy and robustness of the proposed networks in the different approaches.
The performances of the networks are evaluated in different datasets to cover all classes adequately.
In some approaches, we used the top networks introduced in previous articles. To validate the implementation of these networks, due to specialized ground truth, we used the same datasets as those references. Considering the results close to those published in the references, we refrain from republishing them.

We examine the performance of the proposed networks with quantitative evaluations and different metrics.
One of the reference indexes for evaluation is accuracy, which measures the overall classification performance based on correctly classified elements \cite{10137425}.
\begin{equation}
Accuracy=\frac{Number\:of\:Correct\:Predictions}{Total\:Number\:of\:Frames}
\end{equation}
where the number of correct predictions is determined in relation to the total number of frames.
Also, we use the F1\underline{ }score criterion as another principal evaluation criterion which is defined as \cite{shao2021semantic}:
\begin{equation}
F1\underline{\:\:}score=2\times \frac{Precision\times Recall}{Precision+Recall}
\end{equation}
where precision and recall are calculated as follows \cite{shao2021semantic}:
\begin{equation}
Precision=\frac{TP}{TP+FP}
\end{equation}
\begin{equation}
Recall=\frac{TP}{TP+FN}
\end{equation}
where TP is the predicted true-positive value; FP is the predicted false-positive value; and FN is the predicted false-negative value.

For the first time, we classify road types based on image data.
For this purpose, we select some of the most accurate classifiers and train them with the same datasets.
The comparison results are presented in Table II.
Compared to the SVM\cite{hearst1998support} classifier and Vgg16\cite{simonyan2014very} classifier, our method composed of the improved ResNet50 classifier is more accurate. 

\begin{table}[h!]
\centering
\caption{Evaluation of Road-Net Approach}
\begin{tabular}{c c c c c c} 
 \hline
{{Test}} &\multirow{2}{*}{{\:\:Images\:\:}} & {{Accuracy}} & {{Accuracy}} & {{Accuracy}}\\ 
{{Datasets}}& & {\scriptsize{SVM\cite{hearst1998support}}} & {\scriptsize{Vgg16\cite{simonyan2014very}}}& {\scriptsize{Proposed Method}}\\
 \hline
\multirow{2}{*}{{Caltech}} &\multirow{2}{*}{{1225}} &\multirow{2}{*}{{87\%}} &\multirow{2}{*}{{93.9\%}}&\multirow{2}{*}{\textbf{94.1\%}} \\ 
&&&\\
\hline
\multirow{2}{*}{{KITTI}} &\multirow{2}{*}{{579}}  &\multirow{2}{*}{{76.4\%}} &\multirow{2}{*}{\textbf{89.8\%}}& \multirow{2}{*}{{89.3\%}}\\
&&&\\
\hline
\multirow{2}{*}{{TuSimple}} &\multirow{2}{*}{{6408$^{\textbf{a}}$}} &\multirow{2}{*}{{85.3\%}} &\multirow{2}{*}{{92.7\%}}& \multirow{2}{*}{\textbf{93.4\%}}\\
&&&\\
\hline
\multirow{2}{*}{{Total}} &\multirow{2}{*}{{8212}} &\multirow{2}{*}{{84.9\%}} &\multirow{2}{*}{{92.7\%}}& \multirow{2}{*}{{\textbf{93.2\%}}}\\
&&&\\
\hline
\multicolumn{5}{l}{\multirow{2}{*}{$^{\textbf{a}}$The first frame of each sequence.}}
\end{tabular}
\label{table:2}
\end{table}

The result of the weather detection network is presented in Table III. In this table, the superiority of the proposed method over other classifiers can be seen.\par
\begin{table}[H]
\centering
\caption{Evaluation of Weather-Net Approach}
\begin{tabular}{c c c c c c} 
 \hline
{Test}&\multirow{2}{*}{Images} & {Accuracy} &{Accuracy} &{Accuracy}\\ 
{Datasets}&& {\scriptsize{SVM\cite{roser2008classification}}} &{\scriptsize{KNN\&SVM\cite{zhang2016scene}}} &{\scriptsize{Proposed Method}}\\
 \hline
\multirow{2}{*}{TROM} &\multirow{2}{*}{732} & \multirow{2}{*}{87.3\%} & \multirow{2}{*}{\textbf{90.5\%}} &\multirow{2}{*}{90.2\%}\\ 
&&&\\
\hline
\multirow{2}{*}{JUJU}&\multirow{2}{*}{2,045} & \multirow{2}{*}{86.9\%} & \multirow{2}{*}{\textbf{96.2\%}}& \multirow{2}{*}{95.1\%} \\
&&\\
\hline
\multirow{2}{*}{DSDLDE} &\multirow{2}{*}{9,600$^{\textbf{a}}$} & \multirow{2}{*}{79.4\%}& \multirow{2}{*}{85.6\%}& \multirow{2}{*}{\textbf{88.7\%}} \\
&&\\
\hline
\multirow{2}{*}{Total} &\multirow{2}{*}{12,377} & \multirow{2}{*}{81.1\%}& \multirow{2}{*}{87.6\%}& \multirow{2}{*}{\textbf{89.8\%}} \\
&&\\
\hline
\multicolumn{6}{l}{\multirow{2}{*}{$^{\textbf{a}}$Each sequence is divided into 200 equal parts, and the first frame of}}\\
\multicolumn{6}{l}{\multirow{2}{*}{each piece is selected.}}\\
\end{tabular}
\label{table:3}
\end{table}

We trained and tested various networks to select the most accurate classifier for the Light-Net approaches. Tables IV and V show the results of the best networks on three datasets.
\begin{table}[h!]
\centering
\caption{Evaluation of Light-Net (Time \& Tunnel) Approach}
\begin{tabular}{c c c c c c} 
 \hline
{Test}&\multirow{2}{*}{Images} & {Accuracy} &{Accuracy} &{Accuracy}\\ 
{Datasets}&&{\scriptsize{ResNet50\cite{he2016deep}}}& {\scriptsize{Vgg16\cite{simonyan2014very}}} &{{\scriptsize{Proposed Method}}} \\
 \hline
\multirow{2}{*}{TROM} &\multirow{2}{*}{732} & \multirow{2}{*}{95.2\%} & \multirow{2}{*}{92.4\%} &\multirow{2}{*}{\textbf{96.8\%}} \\ 
&&&\\
\hline
\multirow{2}{*}{JUJU} &\multirow{2}{*}{2,045}  & \multirow{2}{*}{93.8\%} & \multirow{2}{*}{\textbf{95.4\%}} &\multirow{2}{*}{94.9\%}\\ 
&&&\\
\hline
\multirow{2}{*}{DSDLDE} &\multirow{2}{*}{9,600} & \multirow{2}{*}{92\%} & \multirow{2}{*}{93.3\%} & \multirow{2}{*}{\textbf{93.7\%}} \\ 
&&&\\
\hline
\multirow{2}{*}{Total} &\multirow{2}{*}{12,377} & \multirow{2}{*}{92.5\%} & \multirow{2}{*}{93.6\%} &\multirow{2}{*}{\textbf{94.1\%}} \\ 
&&&\\
\hline
\end{tabular}
\label{table:4}
\end{table}
\begin{table}[h!]
\centering
\caption{Evaluation of Light-Net (Glare) Approach}
\begin{tabular}{c c c c c c c c} 
 \hline
{\scriptsize{Test}}&\multirow{2}{*}{\scriptsize{Images}} & \multicolumn{2}{c}{\scriptsize{ResNet50\cite{he2016deep}}} &\multicolumn{2}{c}{\scriptsize{Vgg16\cite{simonyan2014very}}} &\multicolumn{2}{c}{{\scriptsize{Proposed Method}}}\\ 
{\scriptsize{Datasets}}&&\scriptsize{Acc{\%}}&\scriptsize{F1}&\scriptsize{Acc{\%}}&\scriptsize{F1}&\scriptsize{Acc{\%}}&\scriptsize{F1}\\
 \hline
\multirow{2}{*}{TROM} &\multirow{2}{*}{\scriptsize{732}}  &\multirow{2}{*}{\scriptsize{78.6}} & \multirow{2}{*}{\scriptsize{0.62}} &\multirow{2}{*}{\scriptsize{77.2}} & \multirow{2}{*}{\scriptsize{0.58}}& \multirow{2}{*}{\textbf{\scriptsize{81.8}}}& \multirow{2}{*}{\textbf{\scriptsize{0.66}}}\\ 
&&&&&&\\
\hline
\multirow{2}{*}{JUJU} &\multirow{2}{*}{\scriptsize{2,045}}& \multirow{2}{*}{\scriptsize{83.7}}& \multirow{2}{*}{\scriptsize{0.55}} & \multirow{2}{*}{\textbf{\scriptsize{85.5}}} &\multirow{2}{*}{\scriptsize{0.56}}& \multirow{2}{*}{\scriptsize{84.9}} &\multirow{2}{*}{\textbf{\scriptsize{0.59}}} \\
&&&&&&\\ 
\hline
\multirow{2}{*}{DSDLDE} &\multirow{2}{*}{\scriptsize{9,600}} &\multirow{2}{*}{\scriptsize{78.12}} &\multirow{2}{*}{\scriptsize{0.49}} & \multirow{2}{*}{\scriptsize{80.6}} &\multirow{2}{*}{\scriptsize{0.58}} & \multirow{2}{*}{\textbf{\scriptsize{83.6}}}& \multirow{2}{*}{\textbf{\scriptsize{0.6}}}\\
&&&&&&\\
\hline
\multirow{2}{*}{Total} &\multirow{2}{*}{\scriptsize{12,377}} &\multirow{2}{*}{\scriptsize{79.1}} &\multirow{2}{*}{\scriptsize{0.55}} & \multirow{2}{*}{\scriptsize{81.2}} &\multirow{2}{*}{\scriptsize{0.58}}& \multirow{2}{*}{\textbf{\scriptsize{83.7}}}& \multirow{2}{*}{\textbf{\scriptsize{0.62}}}\\
&&&\\
\hline
\end{tabular}
\label{table:5}
\end{table}

To check the road margin network, the accuracy and F1 score of three different classifiers on three different datasets are shown in Table VI.\par
\begin{table}[h!]
\centering
\caption{Evaluation of Road Margin-Net Approach}
\begin{tabular}{c c c c c c c ccc} 
 \hline
{Test}&\multirow{2}{*}{Images} & \multicolumn{2}{c}{\scriptsize{SVM\cite{hearst1998support}}} & \multicolumn{2}{c}{\scriptsize{Vgg16\cite{simonyan2014very}}} & \multicolumn{2}{c}{{\scriptsize{Proposed Method}}}\\
{Datasets}& & \scriptsize{Acc\%} &\scriptsize{F1} &\scriptsize{Acc\%} & \scriptsize{F1}& \scriptsize{Acc\%}& \scriptsize{F1} \\ 
\hline
\multirow{2}{*}{TROM} &\multirow{2}{*}{732} &\multirow{2}{*}{{71.2}}&\multirow{2}{*}{{0.81}}  & \multirow{2}{*}{\textbf{79}} &\multirow{2}{*}{\textbf{0.86}}&\multirow{2}{*}{{77.2}}& \multirow{2}{*}{{0.85}}\\ 
&&&\\
\hline
\multirow{2}{*}{JUJU} &\multirow{2}{*}{2,045} &\multirow{2}{*}{73.6}& \multirow{2}{*}{0.81}& \multirow{2}{*}{77.4}& \multirow{2}{*}{0.85}& \multirow{2}{*}{\textbf{79.1}}&\multirow{2}{*}{\textbf{0.86}} \\
&&&\\
\hline
\multirow{2}{*}{DSDLDE} &\multirow{2}{*}{9,600} & \multirow{2}{*}{75.9}& \multirow{2}{*}{0.83}& \multirow{2}{*}{78.8}& \multirow{2}{*}{0.85}& \multirow{2}{*}{\textbf{82.3}}& \multirow{2}{*}{\textbf{0.88}}\\
&&&\\
\hline
\multirow{2}{*}{Total} &\multirow{2}{*}{12,377} &\multirow{2}{*}{75.2}&\multirow{2}{*}{81.8}& \multirow{2}{*}{78.6}& \multirow{2}{*}{0.85} & \multirow{2}{*}{\textbf{81.4}} & \multirow{2}{*}{\textbf{0.86}}\\
&&&\\
\hline
\end{tabular}
\label{table:6}
\end{table}

\subsection{Measurement Limitation}
In the DSD application, we face some limitations which are usually related to the nature of that measurement and are described below:

$\bullet$ \: In the weather approach, there is no precise and clear boundary between some classes, such as foggy or none foggy weather.

$\bullet$ \: The glare approach also suffers from the lack of a clear boundary between the two classes. This challenge exists for both manual and automatic classification.

$\bullet$ \: In the road texture approach, there are various modes for poor road texture. Our network cannot support all of them, and on the other hand, there is no specific criterion to be determined by the user.

$\bullet$ \: In the line quality approach, farther lines will have less impact on the network result than closer lines.

$\bullet$ \: In the road margin approach, in some cases, part of the ROI is covered by the road margin and part by vehicles. In these cases, the network output can vary in almost similar circumstances; on the other hand, there is no clear criterion to be determined by the user.

\begin{table*}[b!]
\caption{General Information of Lane-Specific Datasets}
\begin{center}
\setlength{\tabcolsep}{4.5pt}
\begin{tabular}{|c|c|c|c|c|c|c|c|c|c|c|}
\hline
\multirow{2}{*}{\textbf{\textit{Lane-Specific}}}&\multirow{2}{*}{\textbf{\textit{Publisher}}}&\multirow{2}{*}{\textbf{\textit{Region}}}&\multirow{2}{*}{\textbf{\textit{Release}}}&\multirow{2}{*}{\textbf{\textit{No.}}}&\multirow{2}{*}{\textbf{\textit{Specific}}}&\multicolumn{4}{|c|}{\multirow{2}{*}{\textbf{\textit{Sensors}}}}\\
&&&&&&\multicolumn{4}{|c|}{}\\
\cline{7-10}
{\textbf{\textit{Datasets}}}&{\textbf{\textit{}}}&{\textbf{\textit{}}}&{\textbf{\textit{Year}}}&{\textbf{\textit{of}}}&{\textbf{\textit{Car}}}&\multirow{2}{*}{\begin{turn}{-90}\textbf{\textit{CAM}}\end{turn}}&\multirow{2}{*}{\begin{turn}{-90}\textbf{\textit{Lidar}}\end{turn}}&\multirow{2}{*}{\begin{turn}{-90}\textbf{\textit{GPS}}\end{turn}}&\multirow{2}{*}{\begin{turn}{-90}\textbf{\textit{IMU}}\end{turn}}\\
\multirow{2}{*}{\textbf{\textit{}}}&&&&\multirow{2}{*}{\textbf{\textit{SEQ}}}&\multirow{2}{*}{\textbf{\textit{Make}}}&&&&\\
&&&&&&&&&\\
\hline
\multirow{2}{*}{ \textbf{\textit{Caltech}\cite{Caltech}}}&{\textbf{\textit{Mohamed Alaa El-Dien Aly}}}&{\textbf{\textit{United States}}}&\multirow{2}{*}{\textbf{\textit{2008}}} &\multirow{2}{*}{\textbf{\textit{4}}}&\multirow{2}{*}{\textbf{\textit{Yes}}}&\multirow{2}{*}{{\cmark}}&\multirow{2}{*}{{\xmark}}&\multirow{2}{*}{{\xmark}}&\multirow{2}{*}{{\xmark}}\\
&{\textbf{\textit{Caltech}}}&{\textbf{\textit{(Pasadena, CA)}}}&&&&&&&\\
\hline
\multirow{2}{*}{\textbf{\textit{ROMA}\cite{ROMA}}}&{\textbf{\textit{Jean-Philippe Tarel}}}&\multirow{2}{*}{\textbf{\textit{France}}}&\multirow{2}{*}{\textbf{\textit{2008}}}&\multirow{2}{*}{\textbf{\textit{---}}}&\multirow{2}{*}{\textbf{\textit{NA}}}&\multirow{2}{*}{{\cmark}}&\multirow{2}{*}{{\xmark}} &\multirow{2}{*}{{\xmark}}& \multirow{2}{*}{{\xmark}}\\
&{\textbf{\textit{IFSTTAR}}}& & & & & & &  & \\
\hline
\multirow{2}{*}{\textbf{\textit{Road Marking}\cite{RoadMarking}}}&{\textbf{\textit{Ananth Ranganathan}}}&\multirow{2}{*}{\textbf{\textit{United States}}}&\multirow{2}{*}{\textbf{\textit{2012}}}&\multirow{2}{*}{\textbf{\textit{---}}}&\multirow{2}{*}{\textbf{\textit{Yes}}}& \multirow{2}{*}{{\cmark}}&\multirow{2}{*}{{\xmark}}&\multirow{2}{*}{{\xmark}}&\multirow{2}{*}{{\xmark}} \\
&{\textbf{\textit{Honda Research Institute, USA}}}&&&&&&&&\\
\hline
{\textbf{\textit{KITTI}\cite{kitti}}}&\multirow{2}{*}{\textbf{\textit{KIT \& TTI-C \& HRI-EU}}}&{\textbf{\textit{Germany}}}&\multirow{2}{*}{\textbf{\textit{2013$^{\textbf{a}}$}}}&\multirow{2}{*}{\textbf{\textit{---$^{\textbf{b}}$}}}&\multirow{2}{*}{\textbf{\textit{Yes}}} & \multirow{2}{*}{{\cmark}}&\multirow{2}{*}{{\cmark}}&\multirow{2}{*}{{\cmark}}&\multirow{2}{*}{{\cmark}} \\
{\textbf{\textit{(Road Dataset)}}}&&{\textbf{\textit{(Karlsruhe)}}}&&&&&&&\\
\hline
{\textbf{\textit{DIML}\cite{diml}}}&{\textbf{\textit{Digital Image Media LAB}}}&\multirow{2}{*}{\textbf{\textit{South Korea}}}&\multirow{2}{*}{\textbf{\textit{2014$^{\textit{c}}$}}}&\multirow{2}{*}{\textbf{\textit{565}}}&\multirow{2}{*}{\textbf{\textit{Yes}}}&\multirow{2}{*}{{\cmark}}&\multirow{2}{*}{{\xmark}}&\multirow{2}{*}{{\xmark}}&\multirow{2}{*}{{\xmark}}\\
{\textbf{\textit{(Lane Dataset)}}}&{\textbf{\textit{Yonsei University}}}&&&&&&&&\\
\hline
\multirow{2}{*}{\textbf{\textit{JUJU1006s}\cite{juju}}}&{\textbf{\textit{J. H. Yoo, S.-W. Lee, S.-K. Park, D. H. Kim}}}&\multirow{2}{*}{\textbf{\textit{South Korea}}}&\multirow{2}{*}{\textbf{\textit{2016}}}&\multirow{2}{*}{\textbf{\textit{5}}}&\multirow{2}{*}{\textbf{\textit{No$^{\textbf{d}}$}}}&\multirow{2}{*}{{\cmark}}&\multirow{2}{*}{{\xmark}}&\multirow{2}{*}{{\xmark}}&\multirow{2}{*}{{\xmark}}\\
&{\textbf{\textit{Korea Univ. \& Korea Inst. of Sci. and Technol.}}}&&&&&&&&\\
\hline
\multirow{2}{*}{\textbf{\textit{TROM}\cite{TROM}}}&{\textbf{\textit{AI \& Self-driving LAB}}}&{\textbf{\textit{China}}}&\multirow{2}{*}{\textbf{\textit{2017}}}&\multirow{2}{*}{\textbf{\textit{---}}}&\multirow{2}{*}{\textbf{\textit{No}}}& \multirow{2}{*}{{\cmark}}&\multirow{2}{*}{{\xmark}}&\multirow{2}{*}{{\xmark}}&\multirow{2}{*}{{\xmark}}\\
&{\textbf{\textit{Dept. of Comp.Sci. and Technol., Tsinghua Univ.}}}&{\textbf{\textit{(Beijing)}}}&&&&&&&\\
\hline
{\textbf{\textit{TuSimple}\cite{TUsimple}}}&{\textbf{\textit{Kai Zhou}}}&\multirow{2}{*}{\textbf{\textit{United States}}}&\multirow{2}{*}{\textbf{\textit{2017}}}&\multirow{2}{*}{\textbf{\textit{6408}}}&\multirow{2}{*}{\textbf{\textit{Yes}}}&\multirow{2}{*}{{\cmark}}&\multirow{2}{*}{{\xmark}}&\multirow{2}{*}{{\xmark}}&\multirow{2}{*}{{\xmark}}\\
{\textbf{\textit{(Lane Detn. Chal.)}}}&{\textbf{\textit{TuSimple Company}}}&&&&&&&&\\
\hline
\multirow{2}{*}{\textbf{\textit{DSDLDE}\cite{DSDLDE}}}&{\textbf{\textit{DSD LAB}}}&{\textbf{\textit{United States}}}&\multirow{2}{*}{\textbf{\textit{2017}}}&\multirow{2}{*}{\textbf{\textit{48}}}&\multirow{2}{*}{\textbf{\textit{No}}}&\multirow{2}{*}{{\cmark}}&\multirow{2}{*}{{\xmark}}&\multirow{2}{*}{{\xmark}}&\multirow{2}{*}{{\xmark}}\\
&{\textbf{\textit{Soongsil University}}}&{\textbf{\textit{\& South Korea}}}&&&&&&&\\
\hline
\multirow{2}{*}{\textbf{\textit{ELAS}\cite{ELAS}}}&{\textbf{\textit{RF. Berriel, E.de. Aguiar, AF.De. Souza, T. O.Santos}}}&{\textbf{\textit{Brazil}}}&\multirow{2}{*}{\textbf{\textit{2017}}}&\multirow{2}{*}{\textbf{\textit{22}}}&\multirow{2}{*}{\textbf{\textit{No}}}&\multirow{2}{*}{{\cmark}}&\multirow{2}{*}{{\xmark}}&\multirow{2}{*}{{\xmark}}&\multirow{2}{*}{{\xmark}}\\
&{\textbf{\textit{The Federal University of Espírito Santo}}}&{\textbf{\textit{Espírito Santo}}}&&&&&&&\\
\hline
\multirow{2}{*}{\textbf{\textit{CULane}\cite{CULane}}}&{\textbf{\textit{Xingang Pan}}}&{\textbf{\textit{China}}}&\multirow{2}{*}{\textbf{\textit{2018}}}&\multirow{2}{*}{\textbf{\textit{1275}}}&\multirow{2}{*}{\textbf{\textit{No$^{\textit{e}}$}}}&\multirow{2}{*}{{\cmark}}&\multirow{2}{*}{{\xmark}}&\multirow{2}{*}{{\xmark}}&\multirow{2}{*}{{\xmark}}\\
&{\textbf{\textit{Multimedia LAB, CUHK}}}&{\textbf{\textit{(Beijing)}}}&&&&&&&\\
\hline
{\textbf{\textit{Unsupervised}}}&\multirow{2}{*}{\textbf{\textit{Bosch Company}}}&{\textbf{\textit{United States}}}&\multirow{2}{*}{\textbf{\textit{2019}}}&\multirow{2}{*}{\textbf{\textit{NA}}}&\multirow{2}{*}{\textbf{\textit{Yes}}}&\multirow{2}{*}{{\cmark}}&\multirow{2}{*}{{\cmark}}&\multirow{2}{*}{{\xmark}}&\multirow{2}{*}{{\xmark}}\\
{\textbf{\textit{LLAMAS}\cite{LLAMAS}}}&&{\textbf{\textit{(California)}}}&&&&&&&\\
\hline
\textbf{\textit{Jiqing-}}&{\textbf{\textit{S. Feng, J. Wang, D. Zhu, C. Yuan}}}&{\textbf{\textit{China}}}&\multirow{2}{*}{\textbf{\textit{2019}}}&\multirow{2}{*}{\textbf{\textit{40}}}&\multirow{2}{*}{\textbf{\textit{Yes}}}&\multirow{2}{*}{{\cmark}}&\multirow{2}{*}{{\xmark}}&\multirow{2}{*}{{\xmark}}&\multirow{2}{*}{{\xmark}}\\
\textbf{\textit{Expressway}\cite{jiqing}}&{\textbf{\textit{NSF of Shandong}}}&{\textbf{\textit{(Jiqing Expy)}}}& & &   & &  & &\\
\hline
\multirow{2}{*}{\textbf{\textit{Gemy}\cite{Gemy}}}&{\textbf{\textit{Islam Gamal}}}&\multirow{2}{*}{\textbf{\textit{Egypt}}}&\multirow{2}{*}{\textbf{\textit{2019}}}&\multirow{2}{*}{\textbf{\textit{12}}}&\multirow{2}{*}{\textbf{\textit{NA}}}&\multirow{2}{*}{{\cmark}}&\multirow{2}{*}{{\xmark}}&\multirow{2}{*}{{\xmark}}&\multirow{2}{*}{{\xmark}}\\
&{\textbf{\textit{Cairo University}}}&&&&&&&&\\
\hline
\multirow{2}{*}{\textbf{\textit{TVTLane}\cite{TVTLane}}}&{\textbf{\textit{Q. Zou, H. Jiang, Q. Dai, Y. Yue, L. Chen, Q. Wang}}}&{\textbf{\textit{China \&}}}&\multirow{2}{*}{\textbf{\textit{2019}}}&\multirow{2}{*}{\textbf{\textit{19383}}}&\multirow{2}{*}{\textbf{\textit{Yes}}}&\multirow{2}{*}{{\cmark}}&\multirow{2}{*}{{\xmark}}&\multirow{2}{*}{{\xmark}}&\multirow{2}{*}{{\xmark}}\\
&{\textbf{\textit{Wuhan University \& Sun Yat-Sen University}}}&{\textbf{\textit{United States$^{\textbf{f}}$}}}&&&&&&&\\
\hline
\multirow{2}{*}{\textbf{\textit{Real-Life}\cite{Reallife1}$^{\textbf{g}}$}}&{\textbf{\textit{E. Poh Ping, J. Hossen, F. Imaduddin, W. E. Kiong}}}&{\textbf{\textit{Malaysia}}}&\multirow{2}{*}{\textbf{\textit{2019}}}&\multirow{2}{*}{\textbf{\textit{27}}}&\multirow{2}{*}{\textbf{\textit{Yes$^{\textbf{h}}$}}}&\multirow{2}{*}{{\cmark}}&\multirow{2}{*}{{\xmark}} &\multirow{2}{*}{{\xmark$^{\textbf{i}}$}}& \multirow{2}{*}{{\xmark}}\\
&{\textbf{\textit{Multimedia University \& Sebelas Maret University}}}&{\textbf{\textit{(Malacca)}}} & & & & & &  & \\
\hline
\multirow{2}{*}{\textbf{\textit{DET}\cite{DET}}}&{\textbf{\textit{W. Cheng, H. Luo, W. Yang, L. Yu, Sh. Chen, W. Li}}}&\multirow{2}{*}{\textbf{\textit{China}}}&\multirow{2}{*}{\textbf{\textit{2019}}}&\multirow{2}{*}{\textbf{\textit{5}}}&\multirow{2}{*}{\textbf{\textit{Yes}}}&\multirow{2}{*}{{\cmark$^{\textbf{j}}$}}&\multirow{2}{*}{{\xmark}}&\multirow{2}{*}{{\xmark}}&\multirow{2}{*}{{\xmark}}\\
&{\textbf{\textit{Wuhan Univ. \& CelePixel Co. \& Baolong Co.}}}&&&&&&&&\\
\hline
\multirow{2}{*}{\textbf{\textit{VIL-100}\cite{VIL}}}&{\textbf{\textit{Y. Zhang , L. Zhu , W. Feng and Et al.}}}&\multirow{2}{*}{\textbf{\textit{China}}}&\multirow{2}{*}{\textbf{\textit{2021}}}&\multirow{2}{*}{\textbf{\textit{100}}}&\multirow{2}{*}{\textbf{\textit{Yes}}}&\multirow{2}{*}{{\cmark}}&\multirow{2}{*}{{\xmark}}&\multirow{2}{*}{{\xmark}}&\multirow{2}{*}{{\xmark}}\\
&{\textbf{\textit{Tianjin Univ. \& Univ. of Cambridge \& Baolong Co.}}}&&&&&&&&\\
\hline
\multirow{2}{*}{\textbf{\textit{Comma2k19-LD}\cite{Comma2k19-LD}}}&{\textbf{\textit{T. Sato, QA. Chen}}}&{\textbf{\textit{United States}}}&\multirow{2}{*}{\textbf{\textit{2022}}}&\multirow{2}{*}{\textbf{\textit{100}}}&\multirow{2}{*}{\textbf{\textit{Yes}}}&\multirow{2}{*}{{\cmark$^{\textbf{k}}$}}&\multirow{2}{*}{{\xmark}}&\multirow{2}{*}{{\cmark}}&\multirow{2}{*}{{\cmark}}\\
&{\textbf{\textit{University of California, Irvine}}}&{\textbf{\textit{(California)}}}&&&&&&&\\
\hline
\multirow{2}{*}{\textbf{\textit{OpenLane}\cite{OpenLane}}}&{\textbf{\textit{L. Chen, Ch. Sima, Y. Li and Et al.}}}&\multirow{2}{*}{\textbf{\textit{United States}}}&\multirow{2}{*}{\textbf{\textit{2022}}}&\multirow{2}{*}{\textbf{\textit{1000}}}&\multirow{2}{*}{\textbf{\textit{Yes}}}&\multirow{2}{*}{{\cmark}}&\multirow{2}{*}{{\xmark}}&\multirow{2}{*}{{\xmark}}&\multirow{2}{*}{{\xmark}}\\
&{\textbf{\textit{Shanghai AI LAB \& Purdue Univ. \& Mellon Univ.}}}&&&&&&&&\\
\hline
\multirow{2}{*}{\textbf{\textit{SDLane}\cite{SDlane}}}&{\textbf{\textit{D. Jin, W. Park, S. Jeong and Et al.}}}&{\textbf{\textit{Korea}}}&\multirow{2}{*}{\textbf{\textit{2022}}}&\multirow{2}{*}{\textbf{\textit{57}}}&\multirow{2}{*}{\textbf{\textit{Yes}}}&\multirow{2}{*}{{\cmark}}&\multirow{2}{*}{{\xmark}}&\multirow{2}{*}{{\xmark}}&\multirow{2}{*}{{\xmark}}\\
&{\textbf{\textit{42dot Company \& MCL of Korea University}}}&{\textbf{\textit{(Seoul)}}}&&&&&&&\\
\hline
\multicolumn{10}{l}{\multirow{2}{*}{$^{\textbf{a}}$Last Update:09,02,2015.}\quad \quad \quad {\multirow{2}{*}{$^{\textbf{b}}$It contains three different categories of road scenes.}}\quad \quad \quad {\multirow{2}{*}{$^{\textbf{c}}$Last Update:19,03,2018.}}\quad \quad \quad {\multirow{2}{*}{$^{\textbf{d}}$Four sequences with the}}}\\ 
\multicolumn{10}{l}{{\multirow{2}{*}{same vehicle and one sequence with another vehicle.}}\quad \quad \quad {\multirow{2}{*}{$^{\textbf{e}}$Six different vehicles driven by different drivers.}} \quad \quad \:\:\:\:{\multirow{2}{*}{$^{\textbf{f}}$These sequences are constructed}}}\\ 
\multicolumn{10}{l}{{\multirow{2}{*}{on TuSimple lane detection dataset.}}\quad \quad \quad {\multirow{2}{*}{$^{\textbf{g}}$See \cite{em2019vision} for all dataset addresses.}}\quad \quad \quad {\multirow{2}{*}{$^{\textbf{h}}$In 23 sequences, the steering wheel angle data is available.}}}\\ 
\multicolumn{10}{l}{\multirow{2}{*}{$^{\textbf{i}}$In 23 sequences, the car speed data is available.}\quad \quad \quad {\multirow{2}{*}{$^{\textbf{j}}$Dynamic Vision Sensor (DVS)}}\quad \quad \quad {\multirow{2}{*}{$^{\textbf{k}}$It includes GNSS measurements and all CAN data.}}}\\ 
\end{tabular}
\label{tabel:7}
\end{center}
\end{table*}

\begin{table*}[b!]
\caption{Camera Sensor Information of Datasets}
\begin{center}
\setlength{\tabcolsep}{4.8pt}
\begin{tabular}{|c|c|c|c|c|c|c|c|c|c|c|c|c|c|c|c|c|c|c|c|c|c|}
\hline
\multirow{2}{*}{\textbf{\textit{Lane-Specific}}}&\multirow{2}{*}{\textbf{\textit{Camera System /}}}&\multicolumn{2}{|c|}{\multirow{2}{*}{\textbf{\textit{C-Type}}}}&\multirow{2}{*}{\textbf{\textit{Cam}}}&\multirow{2}{*}{\begin{turn}{-90}{{\textbf{\textit{Type$^{\textbf{a}}$\,}}}}\end{turn}}&\multirow{2}{*}{\textbf{\textit{Frame}}}&\multirow{2}{*}{\textbf{\textit{Frame}}}&\multicolumn{4}{|c|}{\multirow{2}{*}{\textbf{\textit{Frame Number}}}}&\multirow{2}{*}{\begin{turn}{-90}{{\textbf{\textit{GT}}}}\end{turn}}&\multirow{2}{*}{\begin{turn}{-90}{{\textbf{\textit{Annot.}}}\:\,\,}\end{turn}}\\

\multirow{2}{*}{\textbf{\textit{Datasets}}}&\multirow{2}{*}{\textbf{\textit{Camera Sensor}}}&\multicolumn{2}{|c|}{}&\multirow{2}{*}{\textbf{\textit{CAL}}}&&\multirow{2}{*}{\textbf{\textit{Rate(fps)}}}&\multirow{2}{*}{\textbf{\textit{Resolution}}}&\multicolumn{4}{|c|}{}&\multirow{2}{*}{\textbf{\textit{}}}&\multirow{2}{*}{\textbf{\textit{}}}\\
\cline{3-4}\cline{9-12}
&&{\textbf{\textit{M}}}&{\textbf{\textit{S}}}&&&&&{\textbf{\textit{Train}}}&{\textbf{\textit{VAL.}}}&{\textbf{\textit{Test}}}&{\textbf{\textit{All}}}&&\\
\hline
\multirow{2}{*}{ \textbf{\textit{Caltech}\cite{Caltech}}}&\multirow{2}{*}{{\textbf{\textit{NA$^{\textbf{b}}$}}}}&\multirow{2}{*}{\cmark}&\multirow{2}{*}{\xmark}&\multirow{2}{*}{{\textbf{\textit{Yes}}}}&\multirow{2}{*}{\textbf{\textit{I}}}&\multirow{2}{*}{{\textbf{\textit{50}}}}&\multirow{2}{*}{{\textbf{\textit{640*480}}}}&\multirow{2}{*}{\textbf{\textit{---}}}&\multirow{2}{*}{\textbf{\textit{---}}}&\multirow{2}{*}{{\textbf{\textit{---}}}}&\multirow{2}{*}{{\textbf{\textit{1225}}}}&\multirow{2}{*}{\cmark}&\multirow{2}{*}{\xmark}\\
&&&&&&&&&&&&&\\
\hline
\multirow{2}{*}{\textbf{\textit{ROMA}\cite{ROMA}}}&{\textbf{\textit{BASLER A101 \&}}}&\multirow{2}{*}{\cmark}&\multirow{2}{*}{\xmark}&\multirow{2}{*}{\textbf{\textit{Yes}}}&\multirow{2}{*}{\textbf{\textit{I}}}&\multirow{2}{*}{\textbf{\textit{---}}}&{\textbf{\textit{1280*1024}}}&\multirow{2}{*}{\textbf{\textit{---}}}&\multirow{2}{*}{\textbf{\textit{---}}}&\multirow{2}{*}{\textbf{\textit{---}}}&\multirow{2}{*}{\textbf{\textit{117}}}&\multirow{2}{*}{\cmark}&\multirow{2}{*}{\xmark} \\
&{\textbf{\textit{AVTMarlin-F145C2C}}}& & & && & {\textbf{\textit{1416*1084}}}&&&& &  &\\
\hline
\multirow{2}{*}{\textbf{\textit{Road Marking}\cite{RoadMarking}}}&\textbf{\textit{Point Grey}}&\multirow{2}{*}{\cmark}&\multirow{2}{*}{\xmark}&\multirow{2}{*}{\textbf{\textit{Yes}}}&\multirow{2}{*}{\textbf{\textit{I}}}&\multirow{2}{*}{\textbf{\textit{---}}}&\multirow{2}{*}{\textbf{\textit{800*600}}}&\multirow{2}{*}{\textbf{\textit{---}}}&\multirow{2}{*}{\textbf{\textit{---}}}&\multirow{2}{*}{\textbf{\textit{---}}}&\multirow{2}{*}{\textbf{\textit{1443}}}&\multirow{2}{*}{\xmark}&\multirow{2}{*}{\xmark}\\
&\textbf{\textit{Grasshopper}}&&&&&&&&&&&&\\
\hline
{\textbf{\textit{KITTI}\cite{kitti}}}&{\textbf{\textit{Point Grey}}}&\multirow{2}{*}{\xmark}&\multirow{2}{*}{\cmark}&\multirow{2}{*}{\textbf{\textit{Yes}}}&\multirow{2}{*}{\textbf{\textit{I}}}&\multirow{2}{*}{\textbf{\textit{10}}}&\multirow{2}{*}{\textbf{\textit{1242*375}}}&\multirow{2}{*}{\textbf{\textit{289}}}&\multirow{2}{*}{\textbf{\textit{---}}}&\multirow{2}{*}{\textbf{\textit{290}}}&\multirow{2}{*}{{\textbf{\textit{579}}}}&\multirow{2}{*}{\cmark$^{\textbf{c}}$}&\multirow{2}{*}{\cmark$^{\textbf{d}}$}\\
{\textbf{\textit{(Road Dataset)}}}&{\textbf{\textit{(FL2-14S3C-C)}}}&&&&&&&&&&&&\\
\hline
{\textbf{\textit{DIML}\cite{diml}}}&\multirow{2}{*}{\textbf{\textit{OV10630}}}&\multirow{2}{*}{\cmark}&\multirow{2}{*}{\xmark}&\multirow{2}{*}{\textbf{\textit{Yes}}}&\multirow{2}{*}{\textbf{\textit{V}}}&\multirow{2}{*}{\textbf{\textit{15}}}&\multirow{2}{*}{\textbf{\textit{1280*800}}}&\multirow{2}{*}{\textbf{\textit{---}}}&\multirow{2}{*}{\textbf{\textit{---}}}&\multirow{2}{*}{\textbf{\textit{---}}}&\multirow{2}{*}{\textbf{\textit{NA}}}&\multirow{2}{*}{\xmark}&\multirow{2}{*}{\xmark}\\
{\textbf{\textit{(Lane Dataset)}}}&&&&&&&&&&&&&\\
\hline
\multirow{2}{*}{\textbf{\textit{JUJU1006s}\cite{juju}}}&\multirow{2}{*}{\textbf{\textit{NA}}}&\multirow{2}{*}{\cmark}&\multirow{2}{*}{\xmark}&\multirow{2}{*}{\textbf{\textit{NA}}}&\multirow{2}{*}{\textbf{\textit{I}}}&\multirow{2}{*}{\textbf{\textit{NA}}}&\multirow{2}{*}{\textbf{\textit{320*240}}}&\multirow{2}{*}{\textbf{\textit{---}}}&\multirow{2}{*}{\textbf{\textit{---}}}&\multirow{2}{*}{\textbf{\textit{---}}}&\multirow{2}{*}{\textbf{\textit{2,045}}}&\multirow{2}{*}{\cmark}&\multirow{2}{*}{\xmark}\\
&&&&&&&&&&&&&\\
\hline
\multirow{2}{*}{\textbf{\textit{TROM}\cite{TROM}}}&\multirow{2}{*}{\textbf{\textit{NA}}}&\multirow{2}{*}{\cmark}&\multirow{2}{*}{\xmark}&\multirow{2}{*}{\textbf{\textit{No}}}&\multirow{2}{*}{\textbf{\textit{I}}}&\multirow{2}{*}{\textbf{\textit{---}}}&\multirow{2}{*}{\textbf{\textit{1280*960}}}&\multirow{2}{*}{\textbf{\textit{522}}}&\multirow{2}{*}{\textbf{\textit{100}}}&\multirow{2}{*}{\textbf{\textit{110}}}&\multirow{2}{*}{\textbf{\textit{732}}}&\multirow{2}{*}{\cmark$^{\textbf{e}}$}&\multirow{2}{*}{\xmark}\\
&&&&&&&&&&&&&\\
\hline
{\textbf{\textit{TuSimple}\cite{TUsimple}}}&\multirow{2}{*}{\textbf{\textit{NA}}}&\multirow{2}{*}{\cmark}&\multirow{2}{*}{\xmark}&\multirow{2}{*}{\textbf{\textit{NA$^{\textbf{f}}$}}}&\multirow{2}{*}{\textbf{\textit{I}}}&\multirow{2}{*}{\textbf{\textit{20}}}&\multirow{2}{*}{\textbf{\textit{1280*720}}}&\multirow{2}{*}{\textbf{\textit{75,520}}}&\multirow{2}{*}{\textbf{\textit{---}}}&\multirow{2}{*}{\textbf{\textit{55,640}}}&\multirow{2}{*}{\textbf{\textit{131,160}}}&\multirow{2}{*}{\xmark$^{\textbf{g}}$}&\multirow{2}{*}{\xmark}\\
{\textbf{\textit{(Lane Detn. Chal.)}}}&&&&&&&&&&&&&\\
\hline
\multirow{2}{*}{\textbf{\textit{DSDLDE}\cite{DSDLDE}}}&\multirow{2}{*}{\textbf{\textit{NA}}}&\multirow{2}{*}{\cmark}&\multirow{2}{*}{\xmark}&\multirow{2}{*}{\textbf{\textit{No}}}&\multirow{2}{*}{\textbf{\textit{V}}}&\multirow{2}{*}{\textbf{\textit{24}}}&\multirow{2}{*}{\textbf{\textit{1920*1080}}}&\multirow{2}{*}{\textbf{\textit{---}}}&\multirow{2}{*}{\textbf{\textit{---}}}&\multirow{2}{*}{\textbf{\textit{---}}}&\multirow{2}{*}{\textbf{\textit{92,000}}}&\multirow{2}{*}{\xmark}&\multirow{2}{*}{\xmark$^{\textbf{h}}$}\\
&&&&&&&&&&&&&\\
\hline
\multirow{2}{*}{\textbf{\textit{ELAS}\cite{ELAS}}}&\multirow{2}{*}{\textbf{\textit{GoPRO HERO 3}}}&\multirow{2}{*}{\cmark}&\multirow{2}{*}{\xmark}&\multirow{2}{*}{\textbf{\textit{No}}}&\multirow{2}{*}{\textbf{\textit{V}}}&\multirow{2}{*}{\textbf{\textit{30}}}&\multirow{2}{*}{\textbf{\textit{640*480}}}&\multirow{2}{*}{\textbf{\textit{---}}}&\multirow{2}{*}{\textbf{\textit{---}}}&\multirow{2}{*}{\textbf{\textit{---}}}&{\textbf{\textit{More than}}}&\multirow{2}{*}{\cmark}&\multirow{2}{*}{\cmark}\\
&&&&&&&&&&&{\textbf{\textit{15,000}}}&&\\
\hline
\multirow{2}{*}{\textbf{\textit{CULane}\cite{CULane}}}&\multirow{2}{*}{\textbf{\textit{NA}}}&\multirow{2}{*}{\cmark}&\multirow{2}{*}{\xmark}&\multirow{2}{*}{\textbf{\textit{NA}}}&\multirow{2}{*}{\textbf{\textit{I}}}&\multirow{2}{*}{\textbf{\textit{NA}}}&\multirow{2}{*}{\textbf{\textit{1640*590}}}&\multirow{2}{*}{\textbf{\textit{88,880}}} &\multirow{2}{*}{\textbf{\textit{9,675}}}&\multirow{2}{*}{\textbf{\textit{34,680}}}&\multirow{2}{*}{\textbf{\textit{133,235}}}&\multirow{2}{*}{\cmark}&\multirow{2}{*}{\xmark}\\                                                                   
&&&&&&&&&&&&&\\
\hline
{\textbf{\textit{Unsupervised}}}&\multirow{2}{*}{\textbf{\textit{NA}}}&\multirow{2}{*}{\cmark}&\multirow{2}{*}{\xmark}&\multirow{2}{*}{\textbf{\textit{NA}}}&\multirow{2}{*}{\textbf{\textit{I}}}&\multirow{2}{*}{\textbf{\textit{NA}}}&\multirow{2}{*}{\textbf{\textit{1280*717}}}&\multirow{2}{*}{\textbf{\textit{58,269}}}&\multirow{2}{*}{\textbf{\textit{20,844}}}&\multirow{2}{*}{\textbf{\textit{20,929}}}&\multirow{2}{*}{\textbf{\textit{100,042}}}&\multirow{2}{*}{\cmark}&\multirow{2}{*}{\xmark}\\
{\textbf{\textit{LLAMAS}\cite{LLAMAS}}}&&&&&&&&&&&&&\\
\hline
\textbf{\textit{Jiqing-}}&\multirow{2}{*}{\textbf{\textit{HZA60 II}}}&\multirow{2}{*}{\cmark}&\multirow{2}{*}{\xmark}&\multirow{2}{*}{\textbf{\textit{NA}}}&\multirow{2}{*}{\textbf{\textit{V}}}&\multirow{2}{*}{\textbf{\textit{30}}}&\multirow{2}{*}{\textbf{\textit{1920*1080}}}&\multirow{2}{*}{\textbf{\textit{---}}}&\multirow{2}{*}{\textbf{\textit{---}}}&\multirow{2}{*}{\textbf{\textit{---}}}&\multirow{2}{*}{\textbf{\textit{210610}}}&\multirow{2}{*}{\cmark}&\multirow{2}{*}{\xmark}\\
\textbf{\textit{Expressway}\cite{jiqing}}&&&&&&&&&&&&&\\
\hline
\multirow{2}{*}{\textbf{\textit{Gemy}\cite{Gemy}}}&{\textbf{\textit{The camera of Sony}}}&\multirow{2}{*}{\cmark}&\multirow{2}{*}{\xmark}&\multirow{2}{*}{\textbf{\textit{No}}}&\multirow{2}{*}{\textbf{\textit{V}}}&\multirow{2}{*}{\textbf{\textit{30}}}&\multirow{2}{*}{\textbf{\textit{640*358}}}&\multirow{2}{*}{\textbf{\textit{---}}}&\multirow{2}{*}{\textbf{\textit{---}}}&\multirow{2}{*}{\textbf{\textit{---}}}&\multirow{2}{*}{\textbf{\textit{26,812}}}&\multirow{2}{*}{\xmark}&\multirow{2}{*}{\xmark}\\
&{\textbf{\textit{Xperia Z5 dual phone}}}&&&&&&&&&&&&\\ 
\hline
\multirow{2}{*}{\textbf{\textit{TVTLane}\cite{TVTLane}}}&\multirow{2}{*}{\textbf{\textit{NA}}}&\multirow{2}{*}{\cmark}&\multirow{2}{*}{\xmark}&\multirow{2}{*}{\textbf{\textit{NA}}}&\multirow{2}{*}{\textbf{\textit{I}}}&\multirow{2}{*}{\textbf{\textit{---}}}&\multirow{2}{*}{\textbf{\textit{128*256}}}&\multirow{2}{*}{\textbf{\textit{9,548}}}&\multirow{2}{*}{\textbf{\textit{---}}}&\multirow{2}{*}{\textbf{\textit{1268}}}&\multirow{2}{*}{\textbf{\textit{39,460$^{\textbf{i}}$}}}&\multirow{2}{*}{\cmark$^{\textbf{j}}$}&\multirow{2}{*}{\xmark}\\
&&&&&&&&&&&&&\\
\hline
\multirow{2}{*}{\textbf{\textit{Real-Life}\cite{Reallife1}$^{\textbf{k}}$}}&\multirow{2}{*}{\textbf{\textit{Logitech C525}}}&\multirow{2}{*}{\cmark}&\multirow{2}{*}{\xmark}&\multirow{2}{*}{\textbf{\textit{No$^{\textbf{l}}$}}}&\multirow{2}{*}{\textbf{\textit{V}}}&\multirow{2}{*}{\textbf{\textit{30}}}&\multirow{2}{*}{\textbf{\textit{320*180}}}&\multirow{2}{*}{\textbf{\textit{---}}}&\multirow{2}{*}{\textbf{\textit{---}}}&\multirow{2}{*}{\textbf{\textit{---}}}&\multirow{2}{*}{\textbf{\textit{69,964}}}&\multirow{2}{*}{\xmark}&\multirow{2}{*}{\xmark}\\
&&&&&&&&&&&&&\\
\hline
\multirow{2}{*}{\textbf{\textit{DET}\cite{DET}}}&{\textbf{\textit{Dynamic Vision}}}&\multirow{2}{*}{\cmark}&\multirow{2}{*}{\xmark}&\multirow{2}{*}{\textbf{\textit{NA}}}&\multirow{2}{*}{\textbf{\textit{I}}}&\multirow{2}{*}{\textbf{\textit{---}}}&\multirow{2}{*}{\textbf{\textit{1280*800}}}&\multirow{2}{*}{\textbf{\textit{---}}}&\multirow{2}{*}{\textbf{\textit{---}}}&\multirow{2}{*}{\textbf{\textit{---}}}&\multirow{2}{*}{\textbf{\textit{5,424}}}&\multirow{2}{*}{\cmark}&\multirow{2}{*}{\cmark}\\
&{\textbf{\textit{Sensor (DVS)}}}&&&&&&&&&&&&\\
\hline
\multirow{2}{*}{\textbf{\textit{VIL-100}\cite{VIL}}}&\multirow{2}{*}{\textbf{\textit{NA}}}&\multirow{2}{*}{\cmark}&\multirow{2}{*}{\xmark}&\multirow{2}{*}{\textbf{\textit{NA}}}&\multirow{2}{*}{\textbf{\textit{I}}}&\multirow{2}{*}{\textbf{\textit{10}}}&{\textbf{\textit{640*368}}}&\multirow{2}{*}{\textbf{\textit{---}}}&\multirow{2}{*}{\textbf{\textit{---}}}&\multirow{2}{*}{\textbf{\textit{---}}}&\multirow{2}{*}{\textbf{\textit{10,000}}}&\multirow{2}{*}{\cmark}&\multirow{2}{*}{\cmark}\\
&&&&&&&{\textbf{\textit{1920*1080}}}&&&&&&\\
\hline
\multirow{2}{*}{\textbf{\textit{Comma2k19-LD}\cite{Comma2k19-LD}}}&{\textbf{\textit{Comma EONs}}}&\multirow{2}{*}{\cmark}&\multirow{2}{*}{\xmark}&\multirow{2}{*}{\textbf{\textit{NA}}}&\multirow{2}{*}{\textbf{\textit{I}}}&\multirow{2}{*}{\textbf{\textit{20}}}&\multirow{2}{*}{\textbf{\textit{1164*874}}}&\multirow{2}{*}{\textbf{\textit{---}}}&\multirow{2}{*}{\textbf{\textit{---}}}&\multirow{2}{*}{\textbf{\textit{---}}}&\multirow{2}{*}{\textbf{\textit{2,000}}}&\multirow{2}{*}{\cmark}&\multirow{2}{*}{\cmark}\\
&{\textbf{\textit{Sony IMX298}}}&&&&&&&&&&&&\\
\hline
\multirow{2}{*}{\textbf{\textit{OpenLane}\cite{OpenLane}}}&\multirow{2}{*}{\textbf{\textit{NA}}}&\multirow{2}{*}{\cmark}&\multirow{2}{*}{\xmark}&\multirow{2}{*}{\textbf{\textit{Yes}}}&\multirow{2}{*}{\textbf{\textit{I}}}&\multirow{2}{*}{\textbf{\textit{10}}}&\multirow{2}{*}{\textbf{\textit{3710*2471}}}&\multirow{2}{*}{\textbf{\textit{---}}}&\multirow{2}{*}{\textbf{\textit{---}}}&\multirow{2}{*}{\textbf{\textit{---}}}&\multirow{2}{*}{\textbf{\textit{200,000}}}&\multirow{2}{*}{\cmark}&\multirow{2}{*}{\cmark}\\
&&&&&&&&&&&&&\\
\hline
\multirow{2}{*}{\textbf{\textit{SDLane}\cite{SDlane}}}&\multirow{2}{*}{\textbf{\textit{NA}}}&\multirow{2}{*}{\cmark}&\multirow{2}{*}{\xmark}&\multirow{2}{*}{\textbf{\textit{NA}}}&\multirow{2}{*}{\textbf{\textit{I}}}&\multirow{2}{*}{\textbf{\textit{NA}}}&\multirow{2}{*}{\textbf{\textit{1920*1208}}}&\multirow{2}{*}{\textbf{\textit{39,000}}}&\multirow{2}{*}{\textbf{\textit{---}}}&\multirow{2}{*}{\textbf{\textit{4,000}}}&\multirow{2}{*}{\textbf{\textit{43,000}}}&\multirow{2}{*}{\cmark}&\multirow{2}{*}{\xmark}\\
&&&&&&&&&&&&&\\
\hline
\multicolumn{14}{l}{{\multirow{2}{*}{$^{\textbf{a}}$I=Image, V=Video.}} \quad\quad\quad {\multirow{2}{*}{$^{\textbf{b}}$The camera intrinsic information (focal length and optical center) is available.}}\quad\quad\quad {\multirow{2}{*}{$^{\textbf{c}}$It is provided for category "um" of}}}\\
\multicolumn{14}{l}{\multirow{2}{*}{training images only.} \quad\quad\quad {\multirow{2}{*}{$^{\textbf{d}}$It is provided for all categories "um, umm, uu" of training images only.}} \quad\quad\quad {\multirow{2}{*}{$^{\textbf{e}}$It is provided for training and validation}}}\\ 
\multicolumn{14}{l}{\multirow{2}{*}{sets only.} \quad\quad\quad \multirow{2}{*}{$^{\textbf{f}}$The view direction of the camera is very close to the driving direction.} \quad\quad\quad {\multirow{2}{*}{$^{\textbf{g}}$Label data is provided for the last frame of each clip}}}\\
\multicolumn{14}{l}{\multirow{2}{*}{in the training sets.} \quad\quad\quad \multirow{2}{*}{$^{\textbf{h}}$In some sequences, the car speed is annotated on each frame.} \quad\quad\quad {\multirow{2}{*}{$^{\textbf{i}}$Training set images augmented by four times.}}}\\
\multicolumn{14}{l}{\multirow{2}{*}{$^{\textbf{j}}$For Trainingset and Testset\#1, 13th frame and 20th frame are labeled in each sequence and in Testset\#2 all frames are labeled.} \quad\quad\quad {\multirow{2}{*}{$^{\textbf{k}}$See \cite{em2019vision} for}}}\\
\multicolumn{14}{l}{\multirow{2}{*}{all dataset addresses.}\quad\quad\quad {\multirow{2}{*}{$^{\textbf{l}}$The camera is attached to the front windshield at the height of 1.045 m above the ground and located at its center.}}}\\
\end{tabular}
\label{tabel:8}
\end{center}
\end{table*}

\begin{table*}[b!]
\caption{Road, Lane, and Line Types in Datasets (In Percent)}
\begin{center}
\setlength{\tabcolsep}{6.25pt}
\begin{tabular}{|c|c|c|c|c|c|c|c|c|c|c|c|c|c|c|c|c|c|c|c|c|c|c|c|c|}
\hline
& \multicolumn{4}{|c|}{\multirow{2}{*}{\textbf{\textit{Road types}}}} &\multicolumn{2}{|c|}{\multirow{2}{*}{\textbf{\textit{Lane types}}}} &\multicolumn{11}{|c|}{\multirow{2}{*}{\textbf{\textit{Line types}}}} \\
&  \multicolumn{4}{|c|}{} & \multicolumn{2}{|c|}{\multirow{2}{*}{\textbf{\textit{}}}} & \multicolumn{11}{|c|}{}\\
\cline{2-18}
\multirow{2}{*}{\textbf{\textit{Lane}}}&{\multirow{2}{*}{\begin{turn}{-90}{\textbf{\textit{Highway}}}\end{turn}}}&{\multirow{2}{*}{\begin{turn}{-90}{\textbf{\textit{Secondary}}}\end{turn}}}&{\multirow{2}{*}{\begin{turn}{-90}{\textbf{\textit{Urban}}}\end{turn}}}&{\multirow{2}{*}{\begin{turn}{-90}{\textbf{\textit{Rural}}}\end{turn}}} &\multirow{2}{*}{\,\,\begin{turn}{-90}{\textbf{\textit{Straight}}}\end{turn}\,}&\multirow{2}{*}{\begin{turn}{-90}{\textbf{\textit{Curve}}}\end{turn}}&\multicolumn{6}{|c|}{\multirow{2}{*}{\textbf{\textit{Double Line}}}}& \multicolumn{4}{|c|}{\multirow{2}{*}{\textbf{\textit{Single Line}}}}&{\multirow{2}{*}{\begin{turn}{-90}{\textbf{\textit{Unknown}}}\end{turn}}}\\
&&&&&&&  \multicolumn{6}{|c|}{}&  \multicolumn{4}{|c|}{}&\\
\cline{8-17}
{\textbf{\textit{Datasets}}}&&&&&&&\multicolumn{2}{|c|}{\multirow{2}{*}{\textbf{\textit{\:Solid-Solid\:}}}}  &\multicolumn{2}{|c|}{\multirow{2}{*}{\textbf{\textit{Solid-Dashed}}}} &\multicolumn{2}{|c|}{\multirow{2}{*}{\textbf{\textit{Dashed-Dashed}}}}& \multicolumn{2}{|c|}{ {\multirow{2}{*}{\textbf{\textit{Solid}}}}}&  \multicolumn{2}{|c|}{{\multirow{2}{*}{\textbf{\textit{Dashed}}}}}&\\
& &&&&&&\multicolumn{2}{|c|}{}&\multicolumn{2}{|c|}{} & \multicolumn{2}{|c|}{} &\multicolumn{2}{|c|}{} & \multicolumn{2}{|c|}{}&\\
\cline{8-17}
 &&&&&&&{\multirow{2}{*}{\textbf{\textit{\:\:W\:\:}}}} & {\multirow{2}{*}{\textbf{\textit{Y}}}}&{\multirow{2}{*}{\textbf{\textit{\:\:W\:\:}}}} & {\multirow{2}{*}{\textbf{\textit{Y}}}} &{\multirow{2}{*}{\textbf{\textit{\:\:\:\:W\:\:\:\:}}}}& {\multirow{2}{*}{\textbf{\textit{Y}}}}&{\multirow{2}{*}{\textbf{\textit{W}}}} & {\multirow{2}{*}{\textbf{\textit{Y}}}}&{\multirow{2}{*}{\textbf{\textit{W}}}} & {\multirow{2}{*}{\textbf{\textit{Y}}}}&\\
& &&& & & & && &&&&&&&&\\
\hline
\multirow{2}{*}{ \textbf{\textit{Caltech}\cite{Caltech}}}&\multirow{2}{*}{{-}}&\multirow{2}{*}{{-}}&\multirow{2}{*}{{100}}&\multirow{2}{*}{{-}}&\multirow{2}{*}{{85}}&\multirow{2}{*}{{15}}&\multirow{2}{*}{{-}}&\multirow{2}{*}{{26}}&\multirow{2}{*}{{-}}&\multirow{2}{*}{{1}}&\multirow{2}{*}{{-}}&\multirow{2}{*}{{-}}&\multirow{2}{*}{{40}}&\multirow{2}{*}{{-}}&\multirow{2}{*}{{33}}&\multirow{2}{*}{{-}}&\multirow{2}{*}{{-}}\\
& & &&& & &&&&&&& && &&\\
\hline
\multirow{2}{*}{\textbf{\textit{ROMA}\cite{ROMA}}}&\multirow{2}{*}{{-}} &\multirow{2}{*}{{-}}&\multirow{2}{*}{{-}} &\multirow{2}{*}{{100}}&\multirow{2}{*}{{68}}&\multirow{2}{*}{{32}}&\multirow{2}{*}{{-}}&\multirow{2}{*}{{-}} &\multirow{2}{*}{{9}} &\multirow{2}{*}{{-}}&\multirow{2}{*}{{-}}&\multirow{2}{*}{{-}}&\multirow{2}{*}{{29}}&\multirow{2}{*}{{-}}&\multirow{2}{*}{{62}}&\multirow{2}{*}{{-}} &\multirow{2}{*}{{-}}\\
& & & & & &&& & & && & &&&&\\
\hline
\multirow{2}{*}{\textbf{\textit{Road Marking}\cite{RoadMarking}}}&\multirow{2}{*}{{-}}&\multirow{2}{*}{{-}}&\multirow{2}{*}{{100}}&\multirow{2}{*}{{-}}&\multirow{2}{*}{{82}}&\multirow{2}{*}{{18}}& \multirow{2}{*}{{-}}&\multirow{2}{*}{{5}} & \multirow{2}{*}{{-}}&\multirow{2}{*}{{6}} & \multirow{2}{*}{{-}}& \multirow{2}{*}{{-}}&\multirow{2}{*}{{49}}&\multirow{2}{*}{{1}}&\multirow{2}{*}{{39}}&\multirow{2}{*}{{-}}&\multirow{2}{*}{{-}}\\
& & & &  &&& & & &&&&& & &&\\
\hline
{\textbf{\textit{KITTI}\cite{kitti}}}&\multirow{2}{*}{{-}}&\multirow{2}{*}{{5}}&\multirow{2}{*}{{67}}&\multirow{2}{*}{{28}}&\multirow{2}{*}{{66}}&\multirow{2}{*}{{34}}&\multirow{2}{*}{{1}}&\multirow{2}{*}{{-}}&\multirow{2}{*}{{-}}&\multirow{2}{*}{{-}}&\multirow{2}{*}{{-}}&\multirow{2}{*}{{-}}&\multirow{2}{*}{{43}}&\multirow{2}{*}{{-}}&\multirow{2}{*}{{56}}&\multirow{2}{*}{{-}}&\multirow{2}{*}{{-}}\\
{\textbf{\textit{(Road Dataset)}}}& &&& & & & &&&&&&& &&&\\
\hline
{\textbf{\textit{DIML}\cite{diml}}}&\multirow{2}{*}{{6}}&\multirow{2}{*}{{49}}&\multirow{2}{*}{{42}}&\multirow{2}{*}{{3}}&\multirow{2}{*}{{54}}&\multirow{2}{*}{{46}}&\multirow{2}{*}{{8}}&\multirow{2}{*}{{6}}&\multirow{2}{*}{{3}}&\multirow{2}{*}{{4}}&\multirow{2}{*}{{1}}&\multirow{2}{*}{{-}}&\multirow{2}{*}{{28}}&\multirow{2}{*}{{6}}&\multirow{2}{*}{{40}}&\multirow{2}{*}{{2}}&\multirow{2}{*}{{2}}\\
{\textbf{\textit{(Lane Dataset)}}}& &&& & & & &&&&&&& &&&\\
\hline
\multirow{2}{*}{\textbf{\textit{JUJU1006s}\cite{juju}}}&\multirow{2}{*}{{67}}&\multirow{2}{*}{{33}}&\multirow{2}{*}{{-}}&\multirow{2}{*}{{-}}&\multirow{2}{*}{{92}}&\multirow{2}{*}{{8}}&\multirow{2}{*}{{-}}&\multirow{2}{*}{{-}}&\multirow{2}{*}{{1}}&\multirow{2}{*}{{-}}&\multirow{2}{*}{{-}}&\multirow{2}{*}{{-}}&\multirow{2}{*}{{54}}&\multirow{2}{*}{{9}}&\multirow{2}{*}{{36}}&\multirow{2}{*}{{-}}&\multirow{2}{*}{{-}}\\
& & & & &&& && &&&&&&&&\\
\hline
\multirow{2}{*}{\textbf{\textit{TROM}\cite{TROM}}}&\multirow{2}{*}{{44}}&\multirow{2}{*}{{5}}&\multirow{2}{*}{{51}}&\multirow{2}{*}{{-}}&\multirow{2}{*}{{52}}&\multirow{2}{*}{{48}}&\multirow{2}{*}{{-}}&\multirow{2}{*}{{-}}&\multirow{2}{*}{{1}}&\multirow{2}{*}{{-}}&\multirow{2}{*}{{-}}&\multirow{2}{*}{{-}}&\multirow{2}{*}{{34}}&\multirow{2}{*}{{3}}&\multirow{2}{*}{{51}}&\multirow{2}{*}{{8}}&\multirow{2}{*}{{3}}\\
& & & & & &&&&&&&&& &&&\\
\hline
{\textbf{\textit{TuSimple}\cite{TUsimple}}}&\multirow{2}{*}{{68}}&\multirow{2}{*}{{32}}&\multirow{2}{*}{{-}}&\multirow{2}{*}{{-}}&\multirow{2}{*}{{57}}&\multirow{2}{*}{{43}}&\multirow{2}{*}{{-}}&\multirow{2}{*}{{2}}&\multirow{2}{*}{{-}}&\multirow{2}{*}{{-}}&\multirow{2}{*}{{2}}&\multirow{2}{*}{{-}}&\multirow{2}{*}{{10}}&\multirow{2}{*}{{8}}&\multirow{2}{*}{{57}}&\multirow{2}{*}{{-}}&\multirow{2}{*}{{21}}\\
{\textbf{\textit{(Lane Detn. Chal.)}}}&&&& & & & && &&&&&&&&\\
\hline
\multirow{2}{*}{\textbf{\textit{DSDLDE}\cite{DSDLDE}}}&\multirow{2}{*}{{54}}&\multirow{2}{*}{{37}}&\multirow{2}{*}{{6}}&\multirow{2}{*}{{3}}&\multirow{2}{*}{{64}} &\multirow{2}{*}{{36}} &\multirow{2}{*}{{-}} &\multirow{2}{*}{{2}}&\multirow{2}{*}{{-}} &\multirow{2}{*}{{1}}&\multirow{2}{*}{{-}}&\multirow{2}{*}{{-}}&\multirow{2}{*}{{29}}&\multirow{2}{*}{{15}}&\multirow{2}{*}{{51}}&\multirow{2}{*}{{1}}&\multirow{2}{*}{{1}}\\
& & & & & &&&& &&&&&&&&\\
\hline
\multirow{2}{*}{\textbf{\textit{CULane}\cite{CULane}}}&\multirow{2}{*}{{31}}&\multirow{2}{*}{{10}}&\multirow{2}{*}{{48}} &\multirow{2}{*}{{11}}&\multirow{2}{*}{{86}}&\multirow{2}{*}{{14}}&\multirow{2}{*}{{2}} &\multirow{2}{*}{{3}}&\multirow{2}{*}{{2}} &\multirow{2}{*}{{4}}&\multirow{2}{*}{{2}}&\multirow{2}{*}{{-}}&\multirow{2}{*}{{39}}&\multirow{2}{*}{{2}}&\multirow{2}{*}{{42}}&\multirow{2}{*}{{2}}&\multirow{2}{*}{{2}}\\
& & & & & &&&& &&&&&&&&\\
\hline
\textbf{\textit{Jiqing-}}&\multirow{2}{*}{{100}}&\multirow{2}{*}{{-}}&\multirow{2}{*}{{-}}&\multirow{2}{*}{{-}}&\multirow{2}{*}{{95}}&\multirow{2}{*}{{5}}&\multirow{2}{*}{{-}}&\multirow{2}{*}{{-}}&\multirow{2}{*}{{-}}&\multirow{2}{*}{{-}}&\multirow{2}{*}{{1}}&\multirow{2}{*}{{1}}&\multirow{2}{*}{{42}}&\multirow{2}{*}{{1}}&\multirow{2}{*}{{54}}&\multirow{2}{*}{{1}}&\multirow{2}{*}{{-}}\\
\textbf{\textit{Expressway}\cite{jiqing}}&&&& & & & && &&&&&&&&\\
\hline
\multirow{2}{*}{\textbf{\textit{Gemy}\cite{Gemy}}}&\multirow{2}{*}{{40}}&\multirow{2}{*}{{60}}&\multirow{2}{*}{{-}}  & \multirow{2}{*}{{-}}&\multirow{2}{*}{{79}}&\multirow{2}{*}{{21}}& \multirow{2}{*}{{-}}&\multirow{2}{*}{{-}} &\multirow{2}{*}{{1}}&\multirow{2}{*}{{-}} &\multirow{2}{*}{{-}}&\multirow{2}{*}{{-}}&\multirow{2}{*}{{54}}&\multirow{2}{*}{{-}}&\multirow{2}{*}{{43}}&\multirow{2}{*}{{-}}&\multirow{2}{*}{{2}}\\
& & & & & &&&& &&&&&&&&\\
\hline
\multirow{2}{*}{\textbf{\textit{TVTLane}\cite{TVTLane}}}&\multirow{2}{*}{{59}}&\multirow{2}{*}{{36}}&\multirow{2}{*}{{1}}&\multirow{2}{*}{{4}}&\multirow{2}{*}{{62}} & \multirow{2}{*}{{38}}& \multirow{2}{*}{{1}}&\multirow{2}{*}{{2}} &\multirow{2}{*}{{1}}&\multirow{2}{*}{{3}} &\multirow{2}{*}{{2}}&\multirow{2}{*}{{-}}&\multirow{2}{*}{{23}}&\multirow{2}{*}{{5}}&\multirow{2}{*}{{45}}&\multirow{2}{*}{{3}}&\multirow{2}{*}{{15}}\\
& & & & & && &&&&&&&&&&\\
\hline
\multirow{2}{*}{\textbf{\textit{Real-Life}\cite{Reallife1}}}&\multirow{2}{*}{{27}}&\multirow{2}{*}{{55}}&\multirow{2}{*}{{18}}&\multirow{2}{*}{{-}}&\multirow{2}{*}{{58}} & \multirow{2}{*}{{42}}& \multirow{2}{*}{{2}}&\multirow{2}{*}{{1}} &\multirow{2}{*}{{1}}&\multirow{2}{*}{{-}} &\multirow{2}{*}{{2}}&\multirow{2}{*}{{-}}&\multirow{2}{*}{{55}}&\multirow{2}{*}{{2}}&\multirow{2}{*}{{37}}&\multirow{2}{*}{{-}}&\multirow{2}{*}{{-}}\\
& & & & & && &&&&&&&&&&\\
\hline
\multirow{2}{*}{\textbf{\textit{VIL-100}\cite{VIL}}}&\multirow{2}{*}{{74}}&\multirow{2}{*}{{12}}&\multirow{2}{*}{{8}}&\multirow{2}{*}{{6}}&\multirow{2}{*}{{68}} & \multirow{2}{*}{{32}}& \multirow{2}{*}{{1}}&\multirow{2}{*}{{2}} &\multirow{2}{*}{{4}}&\multirow{2}{*}{{-}} &\multirow{2}{*}{{-}}&\multirow{2}{*}{{-}}&\multirow{2}{*}{{49}}&\multirow{2}{*}{{1}}&\multirow{2}{*}{{43}}&\multirow{2}{*}{{-}}&\multirow{2}{*}{{-}}\\
& & & & & && &&&&&&&&&&\\
\hline
\multirow{2}{*}{\textbf{\textit{Comma2k19-LD}\cite{Comma2k19-LD}}}&\multirow{2}{*}{{100}}&\multirow{2}{*}{{-}}&\multirow{2}{*}{{-}}&\multirow{2}{*}{{-}}&\multirow{2}{*}{{87}} & \multirow{2}{*}{{13}}& \multirow{2}{*}{{1}}&\multirow{2}{*}{{1}} &\multirow{2}{*}{{1}}&\multirow{2}{*}{{4}} &\multirow{2}{*}{{-}}&\multirow{2}{*}{{1}}&\multirow{2}{*}{{19}}&\multirow{2}{*}{{12}}&\multirow{2}{*}{{59}}&\multirow{2}{*}{{2}}&\multirow{2}{*}{{-}}\\
& & & & & && &&&&&&&&&&\\
\hline
\multirow{2}{*}{\textbf{\textit{SDLane}\cite{SDlane}}}&\multirow{2}{*}{{22}}&\multirow{2}{*}{{17}}&\multirow{2}{*}{{55}}&\multirow{2}{*}{{6}}&\multirow{2}{*}{{73}} & \multirow{2}{*}{{27}}& \multirow{2}{*}{{1}}&\multirow{2}{*}{{5}} &\multirow{2}{*}{{2}}&\multirow{2}{*}{{2}} &\multirow{2}{*}{{1}}&\multirow{2}{*}{{-}}&\multirow{2}{*}{{27}}&\multirow{2}{*}{{16}}&\multirow{2}{*}{{42}}&\multirow{2}{*}{{-}}&\multirow{2}{*}{{4}}\\
& & & & & && &&&&&&&&&&\\
\hline
\end{tabular}
\label{tabel:9}
\end{center}
\end{table*}

\begin{table*}[b!]
\caption{Challenging Scenarios of Datasets (In Percent)}
\begin{center}
\setlength{\tabcolsep}{4.66pt}
\begin{tabular}{|c|c|c|c|c|c|c|c|c|c|c|c|c|c|c|c|c|c|c|c|c|c|c|c|c|c|c|c|c|c|c|c|c|}
\hline
&\multicolumn{26}{|c|}{\multirow{2}{*}{\textbf{\textit{Challenging Situations}}}}\\
&\multicolumn{26}{|c|}{}\\
\cline{2-27}
&\multicolumn{4}{|c|}{\multirow{2}{*}{\textbf{\textit{Weather}}}}&\multicolumn{8}{|c|}{\multirow{2}{*}{\textbf{\textit{Light Conditions}}}}  & \multicolumn{3}{|c|}{\multirow{2}{*}{\textbf{\textit{Road}}}} & \multicolumn{3}{|c|}{\multirow{2}{*}{\textbf{\textit{Line}}}}& \multicolumn{3}{|c|}{\multirow{2}{*}{\textbf{\textit{Traffic}}}}&\multicolumn{2}{|c|}{\multirow{2}{*}{\textbf{\textit{Road}}}}& \multicolumn{3}{|c|}{\multirow{2}{*}{\textbf{\textit{Road}}}} \\
&\multicolumn{4}{|c|}{\multirow{2}{*}{\textbf{\textit{}}}}& \multicolumn{8}{|c|}{}&\multicolumn{3}{|c|}{}&\multicolumn{3}{|c|}{}&\multicolumn{3}{|c|}{}&\multicolumn{2}{|c|}{\multirow{2}{*}{\textbf{\textit{Surface}}}}&\multicolumn{3}{|c|}{\multirow{2}{*}{\textbf{\textit{Margin}}}}\\
\cline{6-13} 
\multirow{2}{*}{\textbf{\textit{Lane}}}& \multicolumn{4}{|c|}{{\textbf{\textit{Conditions}}}}&\multicolumn{4}{|c|}{\multirow{2}{*}{\textbf{\textit{Time \& Tunnel}}}}&{\multirow{2}{*}{\begin{turn}{-90}\textbf{\textit{Glare}}\end{turn}}}&\multicolumn{3}{|c|}{\multirow{2}{*}{\textbf{\textit{Shadow}}}}& \multicolumn{3}{|c|}{\textbf{\textit{Conditions}}}& \multicolumn{3}{|c|}{\textbf{\textit{Conditions}}}& \multicolumn{3}{|c|}{\textbf{\textit{Conditions}}} & \multicolumn{2}{|c|}{\multirow{2}{*}{\textbf{\textit{Marking}}}}& \multicolumn{3}{|c|}{\multirow{2}{*}{\textbf{\textit{}}}}\\
&\multicolumn{4}{|c|}{\textbf{\textit{}}}&\multicolumn{4}{|c|}{\textbf{\textit{}}}&&\multicolumn{3}{|c|}{\textbf{\textit{}}}&\multicolumn{3}{|c|}{\textbf{\textit{}}}&\multicolumn{3}{|c|}{\textbf{\textit{}}}&\multicolumn{3}{|c|}{\textbf{\textit{}}}&\multicolumn{2}{|c|}{\textbf{\textit{}}}& \multicolumn{3}{|c|}{\textbf{\textit{}}}\\
\cline{2-9} 
\cline{11-27} 
\textbf{\textit{Datasets}}& \begin{turn}{-90}\textbf{Clear}\end{turn}& \begin{turn}{-90}\textbf{Rainy}\end{turn}& \begin{turn}{-90}\textbf{Snowy}\end{turn} & \begin{turn}{-90}\textbf{Foggy}\end{turn} &\begin{turn}{-90}\textbf{Day}\end{turn}& \multirow{2}{*}{\begin{turn}{-90}\textbf{SR \& SS}\end{turn}} & \begin{turn}{-90}\textbf{Night}\end{turn} &  \begin{turn}{-90}\textbf{Tunnel}\end{turn} & & \begin{turn}{-90}\textbf{Low}\end{turn} & \begin{turn}{-90}\textbf{Middle}\end{turn} &\begin{turn}{-90}\textbf{High}\end{turn}&\begin{turn}{-90}\textbf{Good \,}\end{turn} & \begin{turn}{-90}\textbf{Middle \,}\end{turn}& \begin{turn}{-90}\textbf{Poor}\end{turn} & \begin{turn}{-90}\textbf{Good \,}\end{turn} & \begin{turn}{-90}\textbf{Middle}\end{turn}&\multirow{2}{*}{\begin{turn}{-90}\textbf{Poor}\end{turn}}&\begin{turn}{-90}\textbf{Low \,}\end{turn} & \begin{turn}{-90}\textbf{Middle}\end{turn}&\multirow{2}{*}{\begin{turn}{-90}\textbf{High}\end{turn}}&\multirow{2}{*}{\begin{turn}{-90}\textbf{C \& SL}\end{turn}} &{\begin{turn}{-90}\textbf{TS \& A $\geqslant$1}\end{turn}} &{\begin{turn}{-90}\textbf{None}\end{turn}}&{\begin{turn}{-90}\textbf{One Side}\end{turn}}&{\begin{turn}{-90}\textbf{Two Side}\end{turn}} \\
\hline
{ \textbf{\textit{Caltech}}}&\multirow{2}{*}{{100}} & \multirow{2}{*}{{-}}& \multirow{2}{*}{{-}}&\multirow{2}{*}{{-}} & \multirow{2}{*}{{100}}& \multirow{2}{*}{{-}}&\multirow{2}{*}{{-}} &\multirow{2}{*}{{-}} & \multirow{2}{*}{{6}}& \multirow{2}{*}{{56}}&\multirow{2}{*}{{21}} &\multirow{2}{*}{{23}} &\multirow{2}{*}{{66}} &\multirow{2}{*}{{30}}&\multirow{2}{*}{{4}} & \multirow{2}{*}{{97}}&\multirow{2}{*}{{3}}&\multirow{2}{*}{{-}} & \multirow{2}{*}{{79}}&\multirow{2}{*}{{20}}&\multirow{2}{*}{{1}}&\multirow{2}{*}{{14}} &\multirow{2}{*}{{19}}&\multirow{2}{*}{{1}}&\multirow{2}{*}{{14}}&\multirow{2}{*}{{85}}\\
\textbf{\cite{Caltech}}& & & & & & & & & & & & & & & & & && & && &&&&\\
\hline
{\textbf{\textit{ROMA}}}&\multirow{2}{*}{{100}} & \multirow{2}{*}{{-}}& \multirow{2}{*}{{-}}&\multirow{2}{*}{{-}} & \multirow{2}{*}{{100}}& \multirow{2}{*}{{-}}&\multirow{2}{*}{{-}} &\multirow{2}{*}{{-}} & \multirow{2}{*}{{6}}& \multirow{2}{*}{{76}}&\multirow{2}{*}{{13}} &\multirow{2}{*}{{11}} &\multirow{2}{*}{{71}} &\multirow{2}{*}{{18}}&\multirow{2}{*}{{11}} & \multirow{2}{*}{{92}}&\multirow{2}{*}{{5}}&\multirow{2}{*}{{3}} & \multirow{2}{*}{{85}}&\multirow{2}{*}{{9}}&\multirow{2}{*}{{6}}&\multirow{2}{*}{{3}} &\multirow{2}{*}{{14}}&\multirow{2}{*}{{5}}&\multirow{2}{*}{{4}}&\multirow{2}{*}{{91}}\\
\textbf{\cite{ROMA}}& & & & & & & & & & & & & & & & & && & && &&&&\\
\hline
{\textbf{\textit{Road}}}&\multirow{2}{*}{{100}} & \multirow{2}{*}{{-}}& \multirow{2}{*}{{-}}&\multirow{2}{*}{{-}} & \multirow{2}{*}{{100}}& \multirow{2}{*}{{-}}&\multirow{2}{*}{{-}} &\multirow{2}{*}{{-}} & \multirow{2}{*}{{9}}& \multirow{2}{*}{{78}}&\multirow{2}{*}{{16}} &\multirow{2}{*}{{6}} &\multirow{2}{*}{{58}} &\multirow{2}{*}{{33}}&\multirow{2}{*}{{9}} & \multirow{2}{*}{{96}}&\multirow{2}{*}{{4}}&\multirow{2}{*}{{-}} & \multirow{2}{*}{{76}}&\multirow{2}{*}{{6}}&\multirow{2}{*}{{18}}&\multirow{2}{*}{{39}} &\multirow{2}{*}{{89}}&\multirow{2}{*}{4}&\multirow{2}{*}{60}&\multirow{2}{*}{36}\\
{\textbf{\textit{Ma.}\cite{RoadMarking}}}& & & & & & & & & & & & & & & & & &&&& & && &&\\
\hline
{\textbf{\textit{KITTI}}}&\multirow{2}{*}{{100}} & \multirow{2}{*}{{-}}& \multirow{2}{*}{{-}}&\multirow{2}{*}{{-}} & \multirow{2}{*}{{100}}& \multirow{2}{*}{{-}}&\multirow{2}{*}{{-}} &\multirow{2}{*}{{-}} & \multirow{2}{*}{{3}}& \multirow{2}{*}{{43}}&\multirow{2}{*}{{18}} &\multirow{2}{*}{{39}} &\multirow{2}{*}{{43}} &\multirow{2}{*}{{30}}&\multirow{2}{*}{{27}} & \multirow{2}{*}{{95}}&\multirow{2}{*}{{3}}&\multirow{2}{*}{{2}} & \multirow{2}{*}{{61}}&\multirow{2}{*}{{21}}&\multirow{2}{*}{{18}}&\multirow{2}{*}{{5}} &\multirow{2}{*}{{26}}&\multirow{2}{*}{{1}}&\multirow{2}{*}{{7}}&\multirow{2}{*}{{92}}\\
\textbf{\cite{kitti}}& & & & & & & & & & & & &  & & && & & && &&&&&\\
\hline
{\textbf{\textit{DIML}}}&\multirow{2}{*}{{88}} & \multirow{2}{*}{{12}}& \multirow{2}{*}{{-}}&\multirow{2}{*}{{-}} & \multirow{2}{*}{{55}}& \multirow{2}{*}{{9}}&\multirow{2}{*}{{24}} &\multirow{2}{*}{{12}} & \multirow{2}{*}{{18}}& \multirow{2}{*}{{83}}&\multirow{2}{*}{{14}} &\multirow{2}{*}{{3}} &\multirow{2}{*}{{76}} &\multirow{2}{*}{{14}}&\multirow{2}{*}{{10}} & \multirow{2}{*}{{61}}&\multirow{2}{*}{{29}}&\multirow{2}{*}{10} & \multirow{2}{*}{{47}}&\multirow{2}{*}{{31}}&\multirow{2}{*}{{22}}&\multirow{2}{*}{{5}} &\multirow{2}{*}{{12}}&\multirow{2}{*}{{3}}&\multirow{2}{*}{{28}}&\multirow{2}{*}{{69}}\\
\textbf{\cite{diml}}& & & & & & & & & & & & & & & &&& & && & && &&\\
\hline
{\textbf{\textit{JUJU}}}&\multirow{2}{*}{{89}} & \multirow{2}{*}{{11}}& \multirow{2}{*}{{-}}&\multirow{2}{*}{{-}} & \multirow{2}{*}{{62}}& \multirow{2}{*}{{-}}&\multirow{2}{*}{{13}} &\multirow{2}{*}{{25}} & \multirow{2}{*}{{21}}& \multirow{2}{*}{{90}}&\multirow{2}{*}{{3}} &\multirow{2}{*}{{7}} &\multirow{2}{*}{{62}} &\multirow{2}{*}{{28}}&\multirow{2}{*}{{10}} & \multirow{2}{*}{{88}}&\multirow{2}{*}{{8}}&\multirow{2}{*}{{4}} & \multirow{2}{*}{{58}}&\multirow{2}{*}{{19}}&\multirow{2}{*}{{23}}&\multirow{2}{*}{{-}} &\multirow{2}{*}{{8}}&\multirow{2}{*}{{4}}&\multirow{2}{*}{{25}}&\multirow{2}{*}{{71}}\\
\textbf{\cite{juju}}& & & & & & & & & & & & & & & & & && & && &&&&\\
\hline
{\textbf{\textit{TROM}}}&\multirow{2}{*}{{90}} & \multirow{2}{*}{{10}}& \multirow{2}{*}{{-}}&\multirow{2}{*}{{-}} & \multirow{2}{*}{{79}}& \multirow{2}{*}{{17}}&\multirow{2}{*}{{3}} &\multirow{2}{*}{{1}} & \multirow{2}{*}{{16}}& \multirow{2}{*}{{90}}&\multirow{2}{*}{{5}} &\multirow{2}{*}{{5}} &\multirow{2}{*}{{92}} &\multirow{2}{*}{{5}}&\multirow{2}{*}{{3}} & \multirow{2}{*}{{91}}&\multirow{2}{*}{{3}}&\multirow{2}{*}{{6}} & \multirow{2}{*}{{22}}&\multirow{2}{*}{{24}}&\multirow{2}{*}{{54}}&\multirow{2}{*}{{20}} &\multirow{2}{*}{{54}}&\multirow{2}{*}{{14}}&\multirow{2}{*}{{41}}&\multirow{2}{*}{{45}}\\
\textbf{\cite{TROM}}& & & & & & & & & & & & & & & & & &&&& & && &&\\
\hline
{\textbf{\textit{TuSimple}}}&\multirow{2}{*}{{100}} & \multirow{2}{*}{{-}}& \multirow{2}{*}{{-}}&\multirow{2}{*}{{-}} & \multirow{2}{*}{{100}}& \multirow{2}{*}{{-}}&\multirow{2}{*}{{-}} &\multirow{2}{*}{{-}} & \multirow{2}{*}{{19}}& \multirow{2}{*}{{74}}&\multirow{2}{*}{{14}} &\multirow{2}{*}{{12}} &\multirow{2}{*}{{63}} &\multirow{2}{*}{{22}}&\multirow{2}{*}{{15}} & \multirow{2}{*}{{57}}&\multirow{2}{*}{{19}}&\multirow{2}{*}{{24}} & \multirow{2}{*}{{44}}&\multirow{2}{*}{{49}}&\multirow{2}{*}{{7}}&\multirow{2}{*}{{-}} &\multirow{2}{*}{{4}}&\multirow{2}{*}{{-}}&\multirow{2}{*}{{15}}&\multirow{2}{*}{{85}}\\
\textbf{\cite{TUsimple}}& & & & & & & & & & & & & & & & & && & &&&&&&\\
\hline
{\textbf{\textit{DSDLDE}}}&\multirow{2}{*}{{39}} & \multirow{2}{*}{{43}}& \multirow{2}{*}{{18}}&\multirow{2}{*}{{6}} & \multirow{2}{*}{{49}}& \multirow{2}{*}{{3}}&\multirow{2}{*}{{43}} &\multirow{2}{*}{{5}} & \multirow{2}{*}{{14}}& \multirow{2}{*}{{97}}&\multirow{2}{*}{{2}} &\multirow{2}{*}{{1}} &\multirow{2}{*}{{78}} &\multirow{2}{*}{{6}}&\multirow{2}{*}{{16}} & \multirow{2}{*}{{81}}&\multirow{2}{*}{{13}}&\multirow{2}{*}{{6}} & \multirow{2}{*}{{38}}&\multirow{2}{*}{{41}}&\multirow{2}{*}{{21}}&\multirow{2}{*}{{1}} &\multirow{2}{*}{{6}}&\multirow{2}{*}{{12}}&\multirow{2}{*}{{42}}&\multirow{2}{*}{{46}}\\
\textbf{\cite{DSDLDE}}& & & & & & & & & & & & & & & & & && & && &&&&\\
\hline
{\textbf{\textit{CULane}}}&\multirow{2}{*}{{98}} & \multirow{2}{*}{{2}}& \multirow{2}{*}{{-}}&\multirow{2}{*}{{2}} & \multirow{2}{*}{{72}}& \multirow{2}{*}{{4}}&\multirow{2}{*}{{21}} &\multirow{2}{*}{{3}} & \multirow{2}{*}{{3}}& \multirow{2}{*}{{89}}&\multirow{2}{*}{{7}} &\multirow{2}{*}{{4}} &\multirow{2}{*}{{91}} &\multirow{2}{*}{{5}}&\multirow{2}{*}{{4}} & \multirow{2}{*}{{74}}&\multirow{2}{*}{{10}}&\multirow{2}{*}{{16}} & \multirow{2}{*}{{29}}&\multirow{2}{*}{{32}}&\multirow{2}{*}{{39}}&\multirow{2}{*}{{9}} &\multirow{2}{*}{{4}}&\multirow{2}{*}{{17}}&\multirow{2}{*}{{35}}&\multirow{2}{*}{{48}}\\
\textbf{\cite{CULane}}& & & & & & & & & & & & & & & & & && & &&&&  &&\\
\hline
\textbf{\textit{Ji-EXP}}&\multirow{2}{*}{{100}} & \multirow{2}{*}{{-}}& \multirow{2}{*}{{-}}&\multirow{2}{*}{{-}} & \multirow{2}{*}{{91}}& \multirow{2}{*}{{-}}&\multirow{2}{*}{{-}} &\multirow{2}{*}{{9}} & \multirow{2}{*}{{3}}& \multirow{2}{*}{{98}}&\multirow{2}{*}{{2}} &\multirow{2}{*}{{-}} &\multirow{2}{*}{{98}} &\multirow{2}{*}{{1}}&\multirow{2}{*}{{1}} & \multirow{2}{*}{{99}}&\multirow{2}{*}{{1}}&\multirow{2}{*}{{-}} & \multirow{2}{*}{{92}}&\multirow{2}{*}{{6}}&\multirow{2}{*}{{2}}&\multirow{2}{*}{{5}} &\multirow{2}{*}{{3}}&\multirow{2}{*}{{1}}&\multirow{2}{*}{{3}}&\multirow{2}{*}{{96}}\\
\textbf{\cite{jiqing}}& & & & & & & & & & & & & & & & & && & &&&& &&\\
\hline
{\textbf{\textit{Gemy}}}&\multirow{2}{*}{{100}} & \multirow{2}{*}{{-}}& \multirow{2}{*}{{-}}&\multirow{2}{*}{{-}} & \multirow{2}{*}{{80}}& \multirow{2}{*}{{-}}&\multirow{2}{*}{{20}} &\multirow{2}{*}{{-}} & \multirow{2}{*}{{18}}& \multirow{2}{*}{{99}}&\multirow{2}{*}{{1}} &\multirow{2}{*}{{-}} &\multirow{2}{*}{{80}} &\multirow{2}{*}{{12}}&\multirow{2}{*}{{8}} & \multirow{2}{*}{{78}}&\multirow{2}{*}{{13}}&\multirow{2}{*}{{9}} & \multirow{2}{*}{{82}}&\multirow{2}{*}{{18}}&\multirow{2}{*}{{-}}&\multirow{2}{*}{{-}} &\multirow{2}{*}{{-}}&\multirow{2}{*}{{-}}&\multirow{2}{*}{{3}}&\multirow{2}{*}{{97}}\\
\textbf{\cite{Gemy}}& & & & & & & & & & & & & & & & & && & && &&&&\\
\hline
{\textbf{\textit{TVTLane}}}&\multirow{2}{*}{{100}} & \multirow{2}{*}{{-}}& \multirow{2}{*}{{-}}&\multirow{2}{*}{{-}} & \multirow{2}{*}{{96}}& \multirow{2}{*}{{3}}&\multirow{2}{*}{{-}} &\multirow{2}{*}{{1}} & \multirow{2}{*}{{17}}& \multirow{2}{*}{{68}}&\multirow{2}{*}{{16}} &\multirow{2}{*}{{16}} &\multirow{2}{*}{{69}} &\multirow{2}{*}{{24}}&\multirow{2}{*}{{7}} & \multirow{2}{*}{{45}}&\multirow{2}{*}{{18}}&\multirow{2}{*}{{37}} & \multirow{2}{*}{{53}}&\multirow{2}{*}{{22}}&\multirow{2}{*}{{25}}&\multirow{2}{*}{{2}} &\multirow{2}{*}{{5}}&\multirow{2}{*}{{2}}&\multirow{2}{*}{{14}}&\multirow{2}{*}{{84}}\\
{\textbf{\cite{TVTLane}}}& & & & & & & & & & & & & & & & & &&  && & && &&\\
\hline
{\textbf{\textit{Real-Life}}}&\multirow{2}{*}{{73}} & \multirow{2}{*}{{27}}& \multirow{2}{*}{{-}}&\multirow{2}{*}{{22}} & \multirow{2}{*}{{59}}& \multirow{2}{*}{{2}}&\multirow{2}{*}{{39}} &\multirow{2}{*}{{-}} & \multirow{2}{*}{{19}}& \multirow{2}{*}{{79}}&\multirow{2}{*}{{9}} &\multirow{2}{*}{{12}} &\multirow{2}{*}{{81}} &\multirow{2}{*}{{16}}&\multirow{2}{*}{{3}} & \multirow{2}{*}{{77}}&\multirow{2}{*}{{12}}&\multirow{2}{*}{{11}} & \multirow{2}{*}{{48}}&\multirow{2}{*}{{33}}&\multirow{2}{*}{{19}}&\multirow{2}{*}{{3}} &\multirow{2}{*}{{5}}&\multirow{2}{*}{{8}}&\multirow{2}{*}{{21}}&\multirow{2}{*}{{71}}\\
{\textbf{\cite{Reallife1}}}& & & & & & & & & & & & & & & & & &&  && & && &&\\
\hline
{\textbf{\textit{VIL-100}}}&\multirow{2}{*}{{100}} & \multirow{2}{*}{{-}}& \multirow{2}{*}{{-}}&\multirow{2}{*}{{4}} & \multirow{2}{*}{{88}}& \multirow{2}{*}{{5}}&\multirow{2}{*}{{7}} &\multirow{2}{*}{{-}} & \multirow{2}{*}{{6}}& \multirow{2}{*}{{83}}&\multirow{2}{*}{{7}} &\multirow{2}{*}{{10}} &\multirow{2}{*}{{87}} &\multirow{2}{*}{{5}}&\multirow{2}{*}{{8}} & \multirow{2}{*}{{76}}&\multirow{2}{*}{{20}}&\multirow{2}{*}{{4}} & \multirow{2}{*}{{66}}&\multirow{2}{*}{{11}}&\multirow{2}{*}{{23}}&\multirow{2}{*}{{6}} &\multirow{2}{*}{{7}}&\multirow{2}{*}{{7}}&\multirow{2}{*}{{14}}&\multirow{2}{*}{{79}}\\
{\textbf{\cite{VIL}}}& & & & & & & & & & & & & & & & & &&  && & && &&\\
\hline
{\textbf{\textit{Comma...}}}&\multirow{2}{*}{{100}} & \multirow{2}{*}{{-}}& \multirow{2}{*}{{-}}&\multirow{2}{*}{{-}} & \multirow{2}{*}{{41}}& \multirow{2}{*}{{33}}&\multirow{2}{*}{{26}} &\multirow{2}{*}{{-}} & \multirow{2}{*}{{2}}& \multirow{2}{*}{{85}}&\multirow{2}{*}{{9}} &\multirow{2}{*}{{6}} &\multirow{2}{*}{{64}} &\multirow{2}{*}{{20}}&\multirow{2}{*}{{16}} & \multirow{2}{*}{{61}}&\multirow{2}{*}{{27}}&\multirow{2}{*}{{12}} & \multirow{2}{*}{{82}}&\multirow{2}{*}{{13}}&\multirow{2}{*}{{5}}&\multirow{2}{*}{{1}} &\multirow{2}{*}{{4}}&\multirow{2}{*}{{3}}&\multirow{2}{*}{{7}}&\multirow{2}{*}{{90}}\\
{\textbf{\cite{Comma2k19-LD}}}& & & & & & & & & & & & & & & & & &&  && & && &&\\
\hline
{\textbf{\textit{SDLane}}}&\multirow{2}{*}{{100}} & \multirow{2}{*}{{-}}& \multirow{2}{*}{{-}}&\multirow{2}{*}{{-}} & \multirow{2}{*}{{95}}& \multirow{2}{*}{{-}}&\multirow{2}{*}{{-}} &\multirow{2}{*}{{5}} & \multirow{2}{*}{{8}}& \multirow{2}{*}{{77}}&\multirow{2}{*}{{14}} &\multirow{2}{*}{{9}} &\multirow{2}{*}{{83}} &\multirow{2}{*}{{5}}&\multirow{2}{*}{{12}} & \multirow{2}{*}{{76}}&\multirow{2}{*}{{17}}&\multirow{2}{*}{{7}} & \multirow{2}{*}{{51}}&\multirow{2}{*}{{23}}&\multirow{2}{*}{{26}}&\multirow{2}{*}{{9}} &\multirow{2}{*}{{18}}&\multirow{2}{*}{{4}}&\multirow{2}{*}{{15}}&\multirow{2}{*}{{81}}\\
{\textbf{\cite{SDlane}}}& & & & & & & & & & & & & & & & & &&  && & && &&\\
\hline
\end{tabular}
\label{tabel:10}
\end{center}
\end{table*}

\section{Results}
\subsection{Investigation Results}
The results of our research led to two groups of lane-specific datasets and global datasets along with the lane semantic segmentation.
In this paper, we focus only on the lane-specific datasets and present the total results including both groups in \cite{DSD}.
The research results consist of the general structure and sensor information sections as follows.

1) \: \textbf{General Information of Datasets:}
This section introduces the publicly available datasets by examining their general information. This information is shown in Table VII, which includes the following:\par
$\bullet$ \: {\textit{Publisher}:} The person or institution that published the dataset, along with its affiliation, indicates the dataset validity.\par
$\bullet$ \: {\textit{Region}:} The type of lane marking, lane width, and line color can vary in different areas. The region represents the country, city, or zone in which the dataset is collected.\par
$\bullet$ \: {\textit{Release Year}:} The dataset collection time is generally close to the time of its release. Furthermore, the release date of the dataset reflects the years that the dataset was available to researchers to evaluate their algorithms.\par
$\bullet$ \: {\textit{Number of Sequences}:} The number of sequences can show the diversity of datasets, but it is noticeable that different datasets have different sequence lengths.\par
$\bullet$ \: {\textit{Specific Car Make}:} The datasets collected by a particular vehicle have a fixed sensor's location, while in others, the location of the sensors will change. The specific car can indicate the uniformity of data in each dataset.\par
$\bullet$ \: {\textit{Sensors}:} The sensors used in the preparation of lane datasets include the camera, Lidar/Ladar, GPS, and IMU.

2) \: \textbf{Sensors Information of Datasets:}
Intelligent vehicles are equipped with various sensors so that the system can make the necessary decisions by collecting and analyzing data.
Camera, LIDAR/LADAR, GPS, and IMU/INS sensors are used to detect road lanes in various features.
Combining multi-modal sensors enhances the vehicle perception system most significantly.
In this section, we review the sensors relevant to the lane detection task and scrutinize the sensors features used in the datasets.

\:\:\:2-1) \: \textit{Camera Sensors}:
Almost all literature in this field use camera data as the principal sensor. 
This is due to the road lane design based on visual perception, vast background knowledge of image processing, and low cost of camera devices.
Although vision-based systems suffer from unfavorable weather, illumination variations, dazzling light, and shadows, they remain widely embraced and will conquer the future of ADAS.
In the following, we examine the camera sensor data from various aspects and show the results on the datasets in Table VIII.
\par
$\bullet$ \: {\textit{Camera Sensor}:} The type of camera sensor is used to collect datasets that can provide us with information such as focal length and the optical center of the sensor.\par
$\bullet$ \: {\textit{Camera Type}:} The number of cameras used to detect road lanes in intelligent vehicles varies, usually as a mono camera or stereo camera.\par
$\bullet$ \: {\textit{Camera Calibration}:} Camera calibration information can be invaluable in a variety of algorithms, making lane detection methods more efficient and effective.\par
$\bullet$ \: {\textit{Data Type}:} Data type includes image or video.\par
$\bullet$ \: {\textit{Frame Rate}:} The frequency at which consecutive images appear can be an effective factor in lane tracking algorithms.\par
$\bullet$ \: {\textit{Frame Resolution:}} Image resolution can have a massive impact on the accuracy of algorithms. As the resolution increases, the accuracy of the algorithms generally increases, but on the other hand, the volume of calculations will also increase.\par
$\bullet$ \: {\textit{Frame Number:}} The number of frames indicates the size of the dataset. Some datasets are classified into three categories: training, validation, and testing when published. However, you do not have to follow this classification.\par
$\bullet$ \: {\textit{Ground Truth}:} One of the most critical parameters of a dataset for evaluating methods is the presence of ground truth.\par
$\bullet$ \: {\textit{Annotation}:} The availability of complementary information from each sequence in the dataset can be a good guide for test and evaluation of lane detection algorithms.\par

\:\:\:2-2) \: \textit{LIDAR/LADAR Sensors}:
LIDAR/LADAR is another principal sensor utilized in most autonomous vehicles and some advanced driver assistance systems (ADASs) due to its high accuracy and robust sensing ability. Multichannel laser lights are used to scan surrounding surfaces in this sensor \cite{li2021study}. 
This sensor provides three-dimensional images where lane markers have higher reflective effects than other road points.

Since LIDAR/LADAR units are active sensors and produce their light, low light conditions or illumination changes do not affect this sensor.
Also, this sensor is helpful in the unstructured road for helping to recognize road boundaries.
It is true that cameras and LIDAR/LADAR combination methods are capable of overcoming many challenges; however, the multimodal sensors must be calibrated together to allow the implementation of these methods.
In this paper, our focus is on the camera sensor, and the LIDAR/LADAR sensor information of the datasets is presented in \cite{DSD}.

\:\:\:2-3) \: \textit{{GPS} \& IMU/INS Sensors}:
Although LIDAR / LADAR sensor data can make systems more accurate, its costs for public transportation are still very high.
In light of this, recent studies are increasingly fusing the Global Positioning System (GPS), the Inertial Measurement Unit (IMU), and the Inertial Measurement Unit (INS) sensors, which are already available on commercial vehicles.

A GPS receiver provides time and location information through a satellite-based navigation system.
However, GPS relies on a constantly updating infrastructure system and only provides up-to-date position information about the vehicle \cite{mccall2006video}.
The IMU sensors are multi-axis combinations of precision gyroscopes, accelerometers, magnetometers, and pressure sensors that are intelligently combined to provide reliable position and motion determination.
Pure inertial navigation is problematic for low-cost IMUs. It is possible to obtain position, velocity, and attitude information from an INS solution.

\subsection{Measurement Results}
The DSD application produces output in Excel format for displaying details to the user.
The Excel output contains sheets that each present the results of one of the approaches.
These results include the global output on all frames of the input dataset and the detailed output on each frame. 
The Excel global output on each sheet represents the number of frames and their corresponding percentages for each class in the classification approach. The partial output of Excel presents the result of the classification approach on each frame separately \cite{DSD}.

This section presents the results of the DSD application on the lane datasets found in the investigation step.
Table IX shows the DSD application results in the accuracy KPI parameters on the datasets, including the percentage of dataset scenes classification in different classes of Road-Net, lane-Net, and line-Net approaches. Based on the specific attributes of the designed system, the Table IX facilitates the selection of an appropriate dataset by researchers more effectively than any other scenario.
Table X also shows the percentage of each of the challenging scenes in the datasets that are the DSD application results in the robustness KPI parameters.
Using Table X, researchers can examine the extent to which algorithms are challenged for each robustness KPI parameter by each dataset. Subsequently, they can select a combination of datasets that encompass challenging scenarios in different parameters.
These two tables contain very valuable information that allows researchers to compare different datasets based on their scenes, choose the appropriate datasets to challenge specific objectives, and check the reliability of lane detection algorithms based on tested datasets.
This information of datasets is published for the first time.

\section{Discussion}
In previous research, a comprehensive study specific to the lane datasets within this extent has not been undertaken, and no appropriate guidelines for selecting a lane dataset have been devised. This paper addresses this gap by systematically collecting and conducting a thorough analysis of available lane datasets. We present an intuitive comparison and offer a dataset selection guideline based on the following perspectives: Publisher: Who, whether an individual or an institution, collected the data? Region and Release Year: Where and when was the data collected? Number of Sequences: What is the extent of variety in the data scenes? Sensors Setup and Data: Which sensors were used, what was their setup during data collection, and what is the sensors data information?

Furthermore, so far, an exceedingly restricted set of lane datasets has been subjected to scrutiny, wherein the lane KPI parameters pertaining to accuracy and robustness have been disclosed. To the best of our knowledge, this study represents the first exploration and publication of KPI parameters for lane datasets in an automated and objective manner. 
Due to the pivotal significance of this information in validating and assessing lane detection systems, extracting these parameters from the datasets is deemed imperative for future endeavors in this domain.

\section{Conclusion \& Future Work}
This paper has presented an efficient investigation of publicly available datasets to support the research, development, and evaluation of the lane detection and tracking systems.
The existing datasets have been studied in great detail to identify parts that can complement each other and cover each other's defects. 
In addition, we publish precious data from their scenes by a new measurement on these datasets.
For this purpose, we present an efficient application that can measure the parameters of lane accuracy and robustness KPIs on each dataset.
The DSD application results on the datasets make it possible to obtain specific features of the datasets that were not available before and create a valuable communication bridge between different datasets \cite{DSD}.

In the near future, we will provide a platform for fair evaluation and comparison of lane detection algorithms implemented on different datasets based on the DSD results.

\ifCLASSOPTIONcaptionsoff
  \newpage
\fi

\bibliographystyle{IEEEtran}

\bibliography{Reference}

@ARTICLE{10137425,
  author={Maghsoumi, Hossein and Masoumi, Nasser and Araabi, Babak Nadjar},
  journal={IEEE Sensors Journal}, 
  title={RoaDSaVe: A Robust Lane Detection Method Based on Validity Borrowing From Reliable Lines}, 
  year={2023},
  volume={23},
  number={13},
  pages={14571-14582},
  doi={10.1109/JSEN.2023.3279052}}

@article{shao2021semantic,
  title={Semantic segmentation for free space and lane based on grid-based interest point detection},
  author={Shao, Mei-En and Haq, Muhamad Amirul and Gao, De-Qin and Chondro, Peter and Ruan, Shanq-Jang},
  journal={IEEE Transactions on Intelligent Transportation Systems},
  volume={23},
  number={7},
  pages={8498--8512},
  year={2021},
  publisher={IEEE}
}

@article{wu2022yolop,
  title={Yolop: You only look once for panoptic driving perception},
  author={Wu, Dong and Liao, Man-Wen and Zhang, Wei-Tian and Wang, Xing-Gang and Bai, Xiang and Cheng, Wen-Qing and Liu, Wen-Yu},
  journal={Machine Intelligence Research},
  volume={19},
  number={6},
  pages={550--562},
  year={2022},
  publisher={Springer}
}

@article{ni2022improved,
  title={An improved deep network-based scene classification method for self-driving cars},
  author={Ni, Jianjun and Shen, Kang and Chen, Yinan and Cao, Weidong and Yang, Simon X},
  journal={IEEE Transactions on Instrumentation and Measurement},
  volume={71},
  pages={1--14},
  year={2022},
  publisher={IEEE}
}

@article{he2015spatial,
  title={Spatial pyramid pooling in deep convolutional networks for visual recognition},
  author={He, Kaiming and Zhang, Xiangyu and Ren, Shaoqing and Sun, Jian},
  journal={IEEE transactions on pattern analysis and machine intelligence},
  volume={37},
  number={9},
  pages={1904--1916},
  year={2015},
  publisher={IEEE}
}

@inproceedings{liu2018path,
  title={Path aggregation network for instance segmentation},
  author={Liu, Shu and Qi, Lu and Qin, Haifang and Shi, Jianping and Jia, Jiaya},
  booktitle={Proceedings of the IEEE conference on computer vision and pattern recognition},
  pages={8759--8768},
  year={2018}
}

@article{mccall2006video,
  title={Video-based lane estimation and tracking for driver assistance: survey, system, and evaluation},
  author={McCall, Joel C and Trivedi, Mohan M},
  journal={IEEE transactions on intelligent transportation systems},
  volume={7},
  number={1},
  pages={20--37},
  year={2006},
  publisher={IEEE}
}

@inproceedings{ronneberger2015u,
  title={U-net: Convolutional networks for biomedical image segmentation},
  author={Ronneberger, Olaf and Fischer, Philipp and Brox, Thomas},
  booktitle={International Conference on Medical image computing and computer-assisted intervention},
  pages={234--241},
  year={2015},
  organization={Springer}
}

@inproceedings{wang2021scaled,
  title={Scaled-yolov4: Scaling cross stage partial network},
  author={Wang, Chien-Yao and Bochkovskiy, Alexey and Liao, Hong-Yuan Mark},
  booktitle={Proceedings of the IEEE/cvf conference on computer vision and pattern recognition},
  pages={13029--13038},
  year={2021}
}

@inproceedings{lin2017feature,
  title={Feature pyramid networks for object detection},
  author={Lin, Tsung-Yi and Doll{\'a}r, Piotr and Girshick, Ross and He, Kaiming and Hariharan, Bharath and Belongie, Serge},
  booktitle={Proceedings of the IEEE conference on computer vision and pattern recognition},
  pages={2117--2125},
  year={2017}
}

@article{wang2022yolov5,
  title={YOLOv5-Fog: A Multiobjective Visual Detection Algorithm for Fog Driving Scenes Based on Improved YOLOv5},
  author={Wang, Hai and Xu, Yansong and He, Youguo and Cai, Yingfeng and Chen, Long and Li, Yicheng and Sotelo, Miguel Angel and Li, Zhixiong},
  journal={IEEE Transactions on Instrumentation and Measurement},
  volume={71},
  pages={1--12},
  year={2022},
  publisher={IEEE}
}

@article{li2021study,
  title={Study of a multi-beam LiDAR perception assessment model for real-time autonomous driving},
  author={Li, Xiaolu and Zhou, Yier and Hua, Baocheng},
  journal={IEEE Transactions on Instrumentation and Measurement},
  volume={70},
  pages={1--15},
  year={2021},
  publisher={IEEE}
}

@article{xing2018advances,
  title={Advances in vision-based lane detection: algorithms, integration, assessment, and perspectives on ACP-based parallel vision},
  author={Xing, Yang and Lv, Chen and Chen, Long and Wang, Huaji and Wang, Hong and Cao, Dongpu and Velenis, Efstathios and Wang, Fei-Yue},
  journal={IEEE/CAA Journal of Automatica Sinica},
  volume={5},
  number={3},
  pages={645--661},
  year={2018},
  publisher={IEEE}
}

@inproceedings{he2016deep,
  title={Deep residual learning for image recognition},
  author={He, Kaiming and Zhang, Xiangyu and Ren, Shaoqing and Sun, Jian},
  booktitle={Proceedings of the IEEE conference on computer vision and pattern recognition},
  pages={770--778},
  year={2016}
}

@article{wang2022v2i,
  title={V2I-CARLA: A Novel Dataset and a Method for Vehicle Reidentification-Based V2I Environment},
  author={Wang, Hai and Yuan, Xin and Cai, Yingfeng and Chen, Long and Li, Yicheng},
  journal={IEEE Transactions on Instrumentation and Measurement},
  volume={71},
  pages={1--9},
  year={2022},
  publisher={IEEE}
}

@article{xu2022accurate,
  title={Accurate Measurement and Evaluation Methodology of Vehicle-Body Symmetry Plane Verified by Absolute Benchmark},
  author={Xu, Guan and Chen, Fang and Li, Xiaotao and Shen, Hui and He, Wei},
  journal={IEEE Transactions on Instrumentation and Measurement},
  volume={71},
  pages={1--12},
  year={2022},
  publisher={IEEE}
}

@article{ibrahim2019weathernet,
  title={WeatherNet: Recognising weather and visual conditions from street-level images using deep residual learning},
  author={Ibrahim, Mohamed R and Haworth, James and Cheng, Tao},
  journal={ISPRS International Journal of Geo-Information},
  volume={8},
  number={12},
  pages={549},
  year={2019},
  publisher={Multidisciplinary Digital Publishing Institute}
}

@article{pang2022fast,
  title={Fast-HBNet: Hybrid Branch Network for Fast Lane Detection},
  author={Pang, Guilin and Zhang, Baopeng and Teng, Zhu and Ma, Nan and Fan, Jianping},
  journal={IEEE Transactions on Intelligent Transportation Systems},
  year={2022},
  publisher={IEEE}
}

@article{wang2020multitask,
  title={Multitask attention network for lane detection and fitting},
  author={Wang, Qi and Han, Tao and Qin, Zequn and Gao, Junyu and Li, Xuelong},
  journal={IEEE transactions on neural networks and learning systems},
  year={2020},
  publisher={IEEE}
}

@article{ai2018automatic,
  title={Automatic pixel-level pavement crack detection using information of multi-scale neighborhoods},
  author={Ai, Dihao and Jiang, Guiyuan and Kei, Lam Siew and Li, Chengwu},
  journal={IEEE Access},
  volume={6},
  pages={24452--24463},
  year={2018},
  publisher={IEEE}
}

@inproceedings{pizzati2019lane,
  title={Lane detection and classification using cascaded CNNs},
  author={Pizzati, Fabio and Allodi, Marco and Barrera, Alejandro and Garc{\'\i}a, Fernando},
  booktitle={International Conference on Computer Aided Systems Theory},
  pages={95--103},
  year={2019},
  organization={Springer}
}

@inproceedings{bailo2017robust,
  title={Robust road marking detection and recognition using density-based grouping and machine learning techniques},
  author={Bailo, Oleksandr and Lee, Seokju and Rameau, Francois and Yoon, Jae Shin and Kweon, In So},
  booktitle={2017 IEEE winter conference on applications of computer vision (WACV)},
  pages={760--768},
  year={2017},
  organization={IEEE}
}

@misc{OpenLane,
  title = {OpenLane},
  howpublished = {\url{https://github.com/OpenPerceptionX/OpenLane}},
  note = {Accessed: 2022-10-28}
}

@misc{SDlane,
  title = {42dot},
  howpublished = {\url{https://www.42dot.ai/akit/dataset/sdlane}},
  note = {Accessed: 2022-10-28}
}

@misc{LLAMAS,
  title = {UNSUPERVISED LLAMAS, THE UNSUPERVISED LABELED LANE MARKERS DATASET},
  howpublished = {\url{https://unsupervised-llamas.com/llamas/}},
  note = {Accessed: 2022-10-28}
}

@article{hearst1998support,
  title={Support vector machines},
  author={Hearst, Marti A. and Dumais, Susan T and Osuna, Edgar and Platt, John and Scholkopf, Bernhard},
  journal={IEEE Intelligent Systems and their applications},
  volume={13},
  number={4},
  pages={18--28},
  year={1998},
  publisher={IEEE}
}

@article{simonyan2014very,
  title={Very deep convolutional networks for large-scale image recognition},
  author={Simonyan, Karen and Zisserman, Andrew},
  journal={arXiv preprint arXiv:1409.1556},
  year={2014}
}

@article{zhang2016scene,
  title={Scene-free multi-class weather classification on single images},
  author={Zhang, Zheng and Ma, Huadong and Fu, Huiyuan and Zhang, Cheng},
  journal={Neurocomputing},
  volume={207},
  pages={365--373},
  year={2016},
  publisher={Elsevier}
}

@inproceedings{roser2008classification,
  title={Classification of weather situations on single color images},
  author={Roser, Martin and Moosmann, Frank},
  booktitle={2008 IEEE intelligent vehicles symposium},
  pages={798--803},
  year={2008},
  organization={IEEE}
}

@misc{Comma2k19-LD,
  title = {Comma2k19 LD},
  howpublished = {\url{https://www.kaggle.com/datasets/tkm2261/comma2k19-ld}},
  note = {Accessed: 2022-10-28}
}

@misc{TUsimple,
  title = {TuSimple/TuSimple-Benchmark},
  howpublished = {\url{https://github.com/TuSimple/tusimple-benchmark}},
  note = {Accessed: 2022-10-28}
}

@misc{TROM,
  title = {TRoM Benchmark},
  howpublished = {\url{http://www.tromai.icoc.me/}},
  note = {Accessed: 2022-10-28}
}

@misc{Gemy,
  title = {Gemy's Dataset},
  howpublished = {\url{https://www.youtube.com/playlist?list=PLdELJ5xai9LhEpkJiT2AVdcjGYVA6iCmO}},
  note = {Accessed: 2022-10-28}
}

@misc{iROADS,
  title = {iROADS Dataset (Intercity Roads and Adverse Driving Conditions)},
  howpublished = {\url{https://ccv.wordpress.fos.auckland.ac.nz/eisats/set-10/}},
  note = {Accessed: 2022-10-28}
}

@misc{DSD,
  title = {Lane Detection and Tracking Datasets},
  howpublished = {\url{https://github.com/Hmaghsoumi/Lane-Detection-and-Tracking-Datasets.git}},
  note = {Accessed: 2022-10-28}
}

@misc{Reallife1,
  title = {Em, Poh Ping (2019), “Clip \#1”, Mendeley Data, V1},
  howpublished = {\url{http://dx.doi.org/10.17632/rkyfwv9hw8.1}},
  note = {Accessed: 2022-10-28}
}

@misc{ROMA,
  title = {ROMA (ROad MArkings) image database},
  howpublished = {\url{http://perso.lcpc.fr/tarel.jean-philippe/bdd/index.html}},
  note = {Accessed: 2022-10-28}
}

@misc{RoadMarking,
  title = {Road Marking Detection},
  howpublished = {\url{http://www.ananth.in/RoadMarkingDetection.html}},
  note = {Accessed: 2022-10-28}
}

@misc{kitti,
  title = {Welcome to the KITTI Vision Benchmark Suite!},
  howpublished = {\url{http://www.cvlibs.net/datasets/kitti/index.php}},
  note = {Accessed: 2022-10-28}
}

@misc{juju,
  title = {juju1006s},
  howpublished = {\url{https://sites.google.com/site/juju1006s/}},
  note = {Accessed: 2022-10-28}
}

@misc{jiqing,
  title = {Jiqing Expressway Dataset},
  howpublished = {\url{https://github.com/vonsj0210/Multi-Lane-Detection-Dataset-with-Ground-Truth}},
  note = {Accessed: 2022-10-28}
}

@misc{diml,
  title = {Yonsei University/Dataset},
  howpublished = {\url{https://diml.yonsei.ac.kr/dataset/}},
  note = {Accessed: 2022-10-28}
}

@misc{CULane,
  title = {CULane Dataset},
  howpublished = {\url{https://xingangpan.github.io/projects/CULane.html}},
  note = {Accessed: 2022-10-28}
}

@misc{Caltech,
  title = {Caltech Lanes Dataset},
  howpublished = {\url{http://www.mohamedaly.info/datasets/caltech-lanes}},
  note = {Accessed: 2022-10-28}
}

@inproceedings{pan2018spatial,
  title={Spatial as deep: Spatial cnn for traffic scene understanding},
  author={Pan, Xingang and Shi, Jianping and Luo, Ping and Wang, Xiaogang and Tang, Xiaoou},
  booktitle={Thirty-Second AAAI Conference on Artificial Intelligence},
  year={2018}
}

@misc{TVTLane,
  title = {Robust Lane Detection From Continuous Driving Scenes Using Deep Neural Networks},
  howpublished = {\url{https://github.com/qinnzou/Robust-Lane-Detection}},
  note = {Accessed: 2022-10-28}
}

@misc{ELAS,
  title = {Ego-Lane Analysis System},
  howpublished = {\url{https://github.com/rodrigoberriel/ego-lane-analysis-system}},
  note = {Accessed: 2022-10-28}
}

@article{yoo2013gradient,
  title={Gradient-enhancing conversion for illumination-robust lane detection},
  author={Yoo, Hunjae and Yang, Ukil and Sohn, Kwanghoon},
  journal={IEEE Transactions on Intelligent Transportation Systems},
  volume={14},
  number={3},
  pages={1083--1094},
  year={2013},
  publisher={IEEE}
}

@article{wang2019lane,
  title={Lane Detection of Curving Road for Structural Highway With Straight-Curve Model on Vision},
  author={Wang, Huifeng and Wang, Yunfei and Zhao, Xiangmo and Wang, Guiping and Huang, He and Zhang, Jiajia},
  journal={IEEE Transactions on Vehicular Technology},
  volume={68},
  number={6},
  pages={5321--5330},
  year={2019},
  publisher={IEEE}
}

@misc{Foggy,
  title = {DOD LS460W Foggy Weather in Taipingshan},
  howpublished = {\url{https://www.youtube.com/watch?v=OBQgMw-YPXU}},
  note = {Accessed: 2022-10-28}
}

@misc{DSDLDE,
  title = {DSDLDE v.0.9: Video Clips for Lane Marking Detection. [Online].},
  howpublished = {\url{https://drive.google.com/file/d/1315Ry7isciL-3nRvU5SCXM_-4meR2MyI/view}},
  note = {Accessed: 2022-10-28}
}

@inproceedings{shirke2019lane,
  title={Lane datasets for lane detection},
  author={Shirke, Suvarna and Udayakumar, R},
  booktitle={2019 International Conference on Communication and Signal Processing (ICCSP)},
  pages={0792--0796},
  year={2019},
  organization={IEEE}
}

@inproceedings{zhang2021vil,
  title={VIL-100: A New Dataset and A Baseline Model for Video Instance Lane Detection},
  author={Zhang, Yujun and Zhu, Lei and Feng, Wei and Fu, Huazhu and Wang, Mingqian and Li, Qingxia and Li, Cheng and Wang, Song},
  booktitle={Proceedings of the IEEE/CVF International Conference on Computer Vision},
  pages={15681--15690},
  year={2021}
}

@article{kang2019test,
  title={Test your self-driving algorithm: An overview of publicly available driving datasets and virtual testing environments},
  author={Kang, Yue and Yin, Hang and Berger, Christian},
  journal={IEEE Transactions on Intelligent Vehicles},
  volume={4},
  number={2},
  pages={171--185},
  year={2019},
  publisher={IEEE}
}

@article{kong2010general,
  title={General road detection from a single image},
  author={Kong, Hui and Audibert, Jean-Yves and Ponce, Jean},
  journal={IEEE Transactions on Image Processing},
  volume={19},
  number={8},
  pages={2211--2220},
  year={2010},
  publisher={IEEE}
}

@article{matas2004robust,
  title={Robust wide-baseline stereo from maximally stable extremal regions},
  author={Matas, Jiri and Chum, Ondrej and Urban, Martin and Pajdla, Tom{\'a}s},
  journal={Image and vision computing},
  volume={22},
  number={10},
  pages={761--767},
  year={2004},
  publisher={Elsevier}
}

@article{mohajerani2019shadow,
  title={Shadow detection in single RGB images using a context preserver convolutional neural network trained by multiple adversarial examples},
  author={Mohajerani, Sorour and Saeedi, Parvaneh},
  journal={IEEE Transactions on Image Processing},
  volume={28},
  number={8},
  pages={4117--4129},
  year={2019},
  publisher={IEEE}
}

@inproceedings{malbog2019mask,
  title={MASK R-CNN for Pedestrian Crosswalk Detection and Instance Segmentation},
  author={Malbog, Mon Arjay},
  booktitle={2019 IEEE 6th International Conference on Engineering Technologies and Applied Sciences (ICETAS)},
  pages={1--5},
  year={2019},
  organization={IEEE}
}

@misc{DET,
  title = {DET: A High-resolution DVS Dataset for Lane Extraction.},
  howpublished = {\url{https://spritea.github.io/DET/}},
  note = {Accessed: 2022-10-28}
}

@misc{VIL,
  title = {VIL-100 Dataset: A Large Annotated Dataset of Video Instance Lane Detection},
  howpublished = {\url{https://github.com/yujun0-0/MMA-Net/tree/main/dataset}},
  note = {Accessed: 2022-10-28}
}

@misc{tencent2019experimental,
  title={Experimental Security Research of Tesla Autopilot},
  author={Tencent Keen Security Lab},
  year={2019},
  publisher={Tencent}
}

@article{em2019vision,
  title={Vision-based lane departure warning framework},
  author={Em, Poh Ping and Hossen, J and Fitrian, Imaduddin and Wong, Eng Kiong},
  journal={Heliyon},
  volume={5},
  number={8},
  pages={e02169},
  year={2019},
  publisher={Elsevier}
}

\begin{IEEEbiography}[{\includegraphics[width=1in,height=1.25in,clip,keepaspectratio]{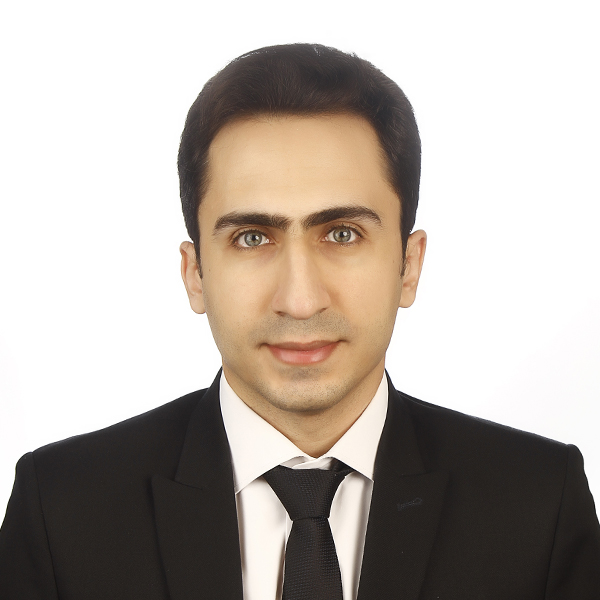}}]{Hossein Maghsoumi}
was born in Tehran, Iran, in 1988. He received the B.Sc. degree from the Islamic Azad University - Saveh Branch, Markazi, Iran, in 2011, and the M.Sc. degree from the K. N. Toosi University of Technology, Tehran, Iran, in 2014, and the Ph.D. degree from the University of Tehran, Tehran, Iran, in 2023, all in Electrical Engineering. From 2019 to 2022, he worked with the Advanced Vehicle and Technology Research LAB at PMDPartner GmbH, Nuremberg, Germany. Autonomous Driving, Machine Learning Systems, Computer Vision, and Pattern Recognition are some of his current activities and research interests.
\end{IEEEbiography}
\begin{IEEEbiography}[{\includegraphics[width=1in,height=1.25in,clip,keepaspectratio]{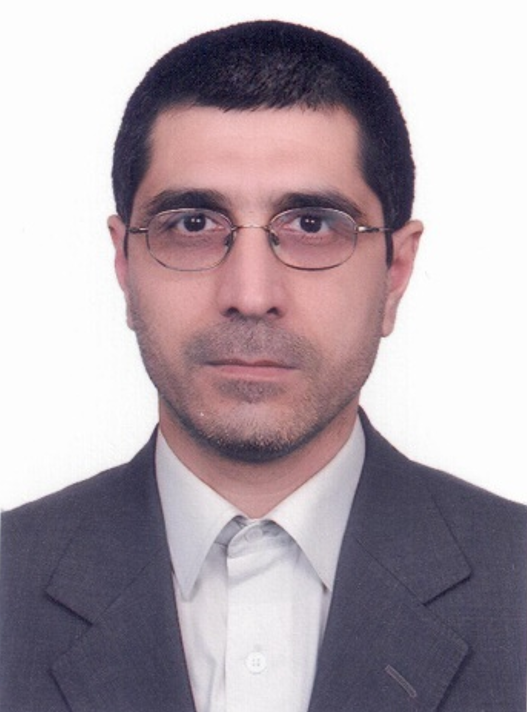}}]{Nasser Masoumi}
received the B.Sc. and M.Sc. degrees in Electrical and Computer Engineering (ECE) from the University of Tehran (UT), Iran, in 1988 and 1990, respectively, and the Ph.D. degree in ECE from the University of Waterloo (UW), Waterloo, Canada, in 2001. 
In 1991, he joined the School of ECE, UT, where he was the Head of the Department of Electronics for four years and then the Associate Chair for Research and Graduate Studies of the School of ECE for three years. He is currently a Professor with the School of ECE, departments of Electronics and Digital Systems, and an Adjunct Professor with the faculty of Entrepreneurship, UT. 
He was the co-founder and the first President of the Science and Technology Park (STP) of UT, from 2005-2006. He was the Vice President for Research and Technology at the UT, from 2014-2015. He has been the founder and the director of Advanced VLSI, and RF Circuits and Systems and Test labs (CST-Lab), since 2003 and 2011, respectively. He is also very active and a professional consultant in Entrepreneurship, STP, incubators, accelerator centers, startup/spin-off companies, and Internationalization of Technology-Based Ventures.  
His current activities and research interests include Smart Sensors (for Automotive, Smart Building, and Structural Health and Environmental Monitoring Systems), IoT Devices and Systems, WSN, Autonomous and Connected Cars, Heterogeneous Integration, Interconnects, Nanowires, EMI/EMC, WLCS Packaging, PCB, Nano/Bio-Technology, VLSI, Signal Integrity and Reliability, RF/Microwave circuits, AI/ML/DL/ANN applications, and CMOS high-performance and low-power design; Entrepreneurial Eco-System, Innovation, Productivity and Performance, Entrepreneurial technology development, NPD, and knowledge management. 
Since 2019, Professor Masoumi has been with the CIARS (Center for Intelligent Antenna and Radio Systems), Department of ECE, at the University of Waterloo as a Visiting Professor. He has supervised several joint projects with CIARS and the Fatigue and Stress Analysis Lab Dept. of MME, UW. He is a member of several internationally recognized scientific and industrial organizations and referee committees for peer-reviewed journals. He has also served as a Scientific Committee Member for many conferences and symposiums. 
\end{IEEEbiography}

\begin{IEEEbiography}[{\includegraphics[width=1in,height=1.25in,clip,keepaspectratio]{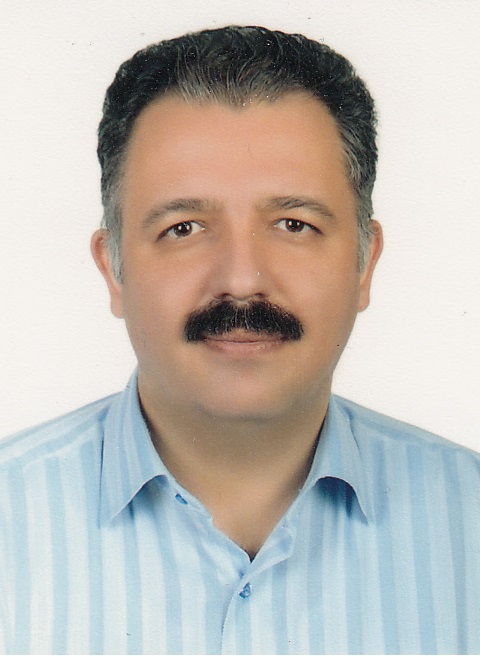}}]{Babak Nadjar Araabi}
was born in Tehran, Iran, in 1969. He received the B.Sc. degree from the Sharif University of Technology, in 1992, the M.Sc. degree from the University of Tehran, in 1996, and the Ph.D. degree from Texas A\&M University, in 2001, all in Electrical Engineering. He joined the School of Electrical Engineering, University of Tehran in 2002, where he is currently a Professor and Founding Director of the Machine Learning and Computational Modeling Lab. From 2002 to 2016, he has been an Adjunct Faculty Member with the School of Cognitive Sciences, Institute for Research in Fundamental Sciences, Tehran. He has authored or coauthored over 150 scientific journal papers. His research interests lie primarily in Machine Learning and Modeling. He is particularly interested in, Pattern Recognition, Machine Vision, Deep Learning, Prediction and Modeling in Complex Environments, Neurofuzzy Systems, and Cognitive Learning Systems.
\end{IEEEbiography}

\end{document}